\documentclass[preprint,12pt,nopreprintline]{elsarticle}
\usepackage[T1]{fontenc}
\usepackage{times}
\usepackage[margin=0.8in,headheight=24pt,headsep=14pt,footskip=28pt]{geometry}
\usepackage{amsmath,amssymb}
\usepackage{graphicx}
\usepackage{xcolor}
\usepackage{booktabs}
\usepackage{tikz}
\usepackage{etoolbox}
\usepackage{fancyhdr}
\definecolor{ink}{HTML}{16394B}
\definecolor{deepteal}{HTML}{12646A}
\definecolor{copper}{HTML}{A8401C}
\newcounter{scattprop}
\newcommand{\thd}[1]{{\bfseries\boldmath #1}}
\usepackage{microtype}
\usepackage{needspace}
\usepackage[hidelinks,bookmarksnumbered=true,bookmarksdepth=3]{hyperref}
\ifdefined\pdfinfoomitdate\pdfinfoomitdate=1\fi
\ifdefined\pdfsuppressptexinfo\pdfsuppressptexinfo=15\fi
\ifdefined\pdftrailerid\pdftrailerid{}\fi
\hypersetup{
  pdftitle={ScattSBDD: Multi-Scale Graph Scattering-Enhanced Diffusion for Structure-Based Drug Design},
  pdfauthor={Abdeljalil Zoubir and Badr Missaoui},
  pdfsubject={Pocket-conditioned ligand generation and paired geometric evaluation on PDBbind},
  pdfkeywords={ScattSBDD, geometric scattering, diffusion, PDBbind},
  pdfcreator={}, pdfproducer={}
}
\makeatletter
\renewcommand{\fnum@figure}{\normalfont\mdseries Figure~\thefigure}
\renewcommand{\fnum@table}{\textbf{Table~\thetable}}
\patchcmd{\emailauthor}{\unskip,\space}{\unskip\newline\hspace*{6.6em}}{}{}
\AtBeginDocument{\let\Hy@author\@empty}
\makeatother

\begin{document}
\begin{frontmatter}
\title{{\fontsize{18}{22}\selectfont\bfseries\color{black} ScattSBDD: Multi-Scale Graph Scattering-Enhanced\\Diffusion for Structure-Based Drug Design}}

\author[um6p]{Abdeljalil~ZOUBIR\corref{cor}}
\ead{abdeljalil.zoubir@um6p.ma}
\author[um6p]{Badr~MISSAOUI}
\ead{badr.missaoui@um6p.ma}
\address[um6p]{UM6P, Rabat, Morocco}
\cortext[cor]{Corresponding author.}

\begin{abstract}
Pocket-conditioned diffusion models such as DiffSBDD generate atomic coordinates and atom types before covalent bonds are assigned. We introduce ScattSBDD, which uses geometric scattering to supervise ligand geometry during denoising. The scattering loss compares the spatial organisation of atomic features in predicted and native ligands across four wavelet scales without introducing trainable parameters. We prove that this loss can distinguish configurations with identical coordinate and pairwise-distance reconstruction errors. For each model, we selected the checkpoint with the lowest diffusion validation loss from a single training run. The selected checkpoints differed in the number of optimiser updates. Each model generated 100 ligands per pocket for 530 matched pockets from the PDBbind v2020 refined set. Before relaxation, the mean Wasserstein-1 distance between generated and native bond-length distributions decreased from 0.155742~\AA{} with DiffSBDD to 0.081435~\AA{} with ScattSBDD, a reduction of 47.71\% (95\% paired bootstrap confidence interval 47.02--48.40\%). The corresponding reduction for bond angles was 15.30\% (95\% confidence interval 14.55--16.05\%). RDKit validity increased from 88.07\% to 90.34\%. In a separate exploratory SELFIES study, adding scattering similarity to synthetic accessibility (SA) scoring increased the proportion of candidates meeting both similarity and SA thresholds from 15.19\% to 25.31\% for four lower-SA references (16 matched reference--seed pairs). This proportion remained near zero for three higher-SA references. On PDBbind, the ScattSBDD checkpoint improved bond-length agreement in all 530 pockets. The reduction in mean distance remained at least 45.16\% after excluding any 100 pockets.
\end{abstract}
\begin{keyword}
geometric scattering \sep structure-based drug design \sep equivariant diffusion \sep
pocket-conditioned ligand generation \sep molecular geometry \sep ligand optimisation
\end{keyword}
\end{frontmatter}

\thispagestyle{empty}
\pagestyle{fancy}
\fancyhf{}
\renewcommand{\sectionmark}[1]{\markboth{#1}{}}
\renewcommand{\subsectionmark}[1]{}
\fancyhead[L]{\color{black}\footnotesize\bfseries ScattSBDD}
\fancyhead[R]{\color{black}\footnotesize\nouppercase{\leftmark}}
\fancyfoot[C]{\color{black}\small\thepage}
\renewcommand{\headrulewidth}{.35pt}
\renewcommand{\headrule}{\hbox to\headwidth{\color{black!36}\leaders\hrule height\headrulewidth\hfill}}
\renewcommand{\footrulewidth}{0pt}
\renewcommand{\floatpagefraction}{.84}
\renewcommand{\topfraction}{.91}
\renewcommand{\bottomfraction}{.85}
\renewcommand{\textfraction}{.07}

\section{Introduction}\label{sec:intro}

Two bonded atoms can move the same distance with very different consequences. Translating them together preserves the bond length. Moving them apart stretches the bond. A coordinate loss can assign the same error to both predictions, even when only one preserves the local geometry.

In structure-based drug design, a generator must preserve internal ligand geometry while placing the ligand in a protein pocket. Equivariant diffusion jointly models atom coordinates and chemical features~\cite{hoogeboom2022edm}. TargetDiff and DiffSBDD condition this process on the protein environment~\cite{guan2023targetdiff,schneuing2024diffsbdd}.

Some generators, including MolDiff, predict bonds together with atom types and positions~\cite{peng2023moldiff}. DiffSBDD reconstructs bonds after sampling. We ask how a denoiser can learn which types of atoms should occupy nearby positions before a bond graph exists.

PoseBusters evaluates internal geometry and receptor contacts separately~\cite{buttenschoen2024posebusters}. We focus on the former. Geometric scattering uses wavelets to describe how signals vary across a graph~\cite{gao2019geometric}. Stability results for perturbations of graph operators~\cite{gama2019diffusion,gama2019stability} motivate applying these filters to the changing geometry of a denoising trajectory.

In \textit{ScattSBDD}, the predicted clean coordinates define a weighted graph. Each atom carries a continuous signal derived from its predicted type. A geometric scattering transform (GST) compares the predicted and native signals across neighbourhood scales. Gradients reach the denoiser through both the coordinates and the type estimates.

Proposition~\ref{prop:typed} identifies the information this comparison adds to a conventional distance loss. Two rearrangements incur the same sum of squared pairwise-distance errors, yet the scattering loss separates them because they place different types of atoms next to each other.

We evaluate the generated ligands using bond lengths and angles measured after reconstruction. Neither distribution enters the training objective. On 530 matched PDBbind pockets, we compare both distributions with those of the native ligand, quantify uncertainty across pockets and examine sensitivity to pilot overlap.

We also investigate a second use of scattering after bond reconstruction. In a separate SELFIES benchmark, we combine similarity to the starting ligand with a synthetic accessibility reward~\cite{ertl2009sa}. Morgan fingerprints provide a measure of reference retention outside the ranking rule.

\section{Related work}\label{relw}

\subsection{Pocket-conditioned generation and ligand geometry}

Pocket-conditioned generators differ in when they commit to molecular connectivity. Pocket2Mol grows a ligand one atom at a time, predicting its position, element and bonds to existing atoms~\cite{peng2022pocket2mol}.

Denoising diffusion~\cite{ho2020ddpm} with equivariant graph neural networks (GNNs)~\cite{satorras2021egnn} instead permits joint updates of all atomic positions. Hoogeboom et al.\ developed this formulation for molecular coordinates and atom types~\cite{hoogeboom2022edm}. TargetDiff and DiffSBDD subsequently conditioned the generation process on a protein pocket~\cite{guan2023targetdiff,schneuing2024diffsbdd}.

Equivariance specifies how predictions transform under rotations and translations. The loss determines how the model penalises internal distortions. MolDiff and MiDi address the consistency of geometry and connectivity by generating bonds jointly with atom types and coordinates~\cite{peng2023moldiff,vignac2023midi}.

DecompDiff introduces separate spatial priors for ligand arms and scaffolds~\cite{guan2023decompdiff}. DeCoDe assigns different noise schedules to internal conformation and binding position~\cite{yang2026decode}. BInD also models noncovalent interactions with the protein~\cite{lee2025bind}.

\subsection{Geometric constraints and evaluation before relaxation}

The stage at which a method imposes geometric constraints affects how its predictions should be evaluated. DrugRPG combines a bond-length penalty during training with steric guidance during reverse diffusion~\cite{liu2026drugrpg}. Lai et al.\ applied molecular mechanics forces during sampling while keeping the generator fixed~\cite{lai2026guidance}.

Even after sampling, local relaxation can substantially alter the apparent quality of a generator. In their GenBench3D preprint, Baillif et al.~\cite{baillif2024genbench3d} reported that only 0--11\% of unrelaxed samples passed their conformational checks across six generators. Local relaxation improved the pass rate for all six.

The choice of endpoint matters for the same reason. PoseBusters tests internal geometry separately from clashes with the receptor~\cite{buttenschoen2024posebusters}. Sanjrani et al.\ examined whether generated poses recovered interactions observed in experimental complexes~\cite{sanjrani2025benchmark}, while MolGenBench found that generators recovered scaffolds of known active compounds more readily than the complete molecules~\cite{cao2026molgenbench}. 

We therefore assess bond distributions before relaxation and report graph validity and receptor scores separately.

\subsection{Wavelets and geometric scattering on molecular graphs}

Wavelets describe how the distribution of a signal changes with the scale of its neighbourhood. Coifman and Maggioni used powers of a diffusion operator to construct successively coarser representations~\cite{coifman2006wavelets}. Hammond et al.\ defined wavelets through functions of the graph Laplacian~\cite{hammond2011spectral}. Shuman et al.\ showed how overlapping spectral windows, including Hann windows, can form a tight frame~\cite{shuman2015frames}.

Diffusion filters compare signals at different walk lengths, whereas Hann windows select spectral bands. The walk length sets the scale of a neighbourhood within one molecular graph. It is distinct from the diffusion timestep that sets the noise level of a ligand.

A six-membered ring illustrates what filtering can preserve after pooling. Consider an unweighted ring with two nitrogen atoms and four carbon atoms. A binary nitrogen indicator has mean \(1/3\) whether the nitrogen atoms are adjacent or opposite.

For a lazy walk \(P\) that retains half the signal at each atom and takes a quarter from each neighbour, the high-pass filter \(I-P\) gives a response of \(1/4\) at either nitrogen in the adjacent arrangement and \(1/2\) in the opposite arrangement. Summing the absolute responses over the ring gives \(1\) and \(2\), respectively. The filtered signal thus distinguishes two arrangements with identical elemental composition.

Mallat's scattering transform cascades wavelet filters and modulus operations so that the magnitude of a response at one scale can be analysed at another before averaging~\cite{mallat2012scattering}. Gao et al.\ summarised these responses on graphs by their moments~\cite{gao2019geometric}, and Gama et al.\ established stability bounds under specified perturbations of the graph operator~\cite{gama2019diffusion,gama2019stability}. Min et al.\ combined scattering and graph convolutions to preserve variations that repeated neighbourhood averaging can attenuate~\cite{min2020scattering}.

\subsection{From molecular descriptors to a differentiable scattering loss}

The choice of molecular representation determines which structural changes a wavelet can detect. Eickenberg et al.\ applied solid harmonic wavelets to approximate electronic densities~\cite{eickenberg2018solid}, while ClassicalGSG compared bond graphs with distance-weighted graphs for predicting partition coefficients~\cite{donyapour2021classicalgsg}. Bhaskar et al.\ used geometric scattering to structure the latent space of a molecular graph generator~\cite{bhaskar2022molecular}.

In GeoScatt-GNN, Zoubir~and~Missaoui~\cite{zoubir2026geoscatt} studied diffusion and tight Hann wavelets for Ames mutagenicity prediction. They selected four scales for each family using a scattering energy criterion and combined scattering features with Graph Isomorphism Network embeddings. Their \(\mathrm{MOLG}^{3}\)-SAGE architecture used 588 diffusion coefficients and seven entries from the Hann branch to compute similarities between molecules.

During denoising in DiffSBDD, the predicted ligand has no assigned bonds. ScattSBDD therefore constructs separate graphs for the predicted and native ligands, weighting each edge by a function of the interatomic distance.

At a given diffusion timestep, the loss compares geometric scattering transform (GST) coefficients across four graph scales. Moving an atom changes its incident edge weights and the resulting wavelet responses. This dependence allows the discrepancy to supply a gradient to the coordinate prediction before bond reconstruction.

\subsection{Reference retention during ligand optimisation}

A reference molecule can constrain which candidates enter a search or influence how candidates are ranked. Jin et al.\ required a minimum fingerprint similarity to the starting molecule~\cite{jin2018junction}. Other methods intervene at different points in the search. DecompOpt selects ligand arms for individual subpockets~\cite{zhou2024decompopt}, PILOT guides denoising trajectories by importance sampling~\cite{cremer2024pilot}, and Lee et al.\ fine-tuned a Bayesian flow network with normalised rewards~\cite{lee2025multireward}.

Gao and Coley showed that favouring synthetic accessibility can reduce gains on the primary objective~\cite{gao2020synthesizability}. The Practical Molecular Optimisation benchmark further highlighted the importance of a common evaluation budget~\cite{gao2022pmo}.

To isolate ranking, we hold the SELFIES edit rule~\cite{krenn2020selfies} and proposal budget fixed. After bond reconstruction, we compare every candidate with the original ligand.

At the chosen depth, the Hann branch returns seven feature means before any spectral filtering. The diffusion branch captures variation across bonded neighbourhoods. This representation is insensitive to conformational changes at fixed connectivity and atomic attributes. We combine scattering similarity with a reward derived from synthetic accessibility~\cite{ertl2009sa} and measure retention using Morgan fingerprints~\cite{rogers2010ecfp}, which play no role in ranking.

\subsection{Geometric supervision in flow matching}

Flow matching models that estimate the clean ligand at intermediate times provide another setting in which to test a scattering loss. Perturbed Flow Matching penalises bond-length errors and ligand--protein clashes separately~\cite{yu2026pfm}. Building on SemlaFlow~\cite{irwin2025semlaflow}, FLOWR learns to predict the clean ligand using a coordinate loss and categorical losses for atom types, bond orders and charges~\cite{cremer2026flowr}.

On SPINDR, mean strain energy for FLOWR at 100 steps was lower than for PILOT (90.05 versus 120.10~kcal/mol) but exceeded the test-set mean of 43.27~kcal/mol. Force-field relaxation reduced the FLOWR mean to 28.05~kcal/mol~\cite{cremer2026flowr}.

FLOWR.ROOT adds explicit bond-length and bond-angle penalties~\cite{cremer2026root}. A rotation about the central bond of a four-atom chain can preserve both quantities while changing the distance between the terminal atoms. The resulting change in their Gaussian edge weight can affect several wavelet responses, although the pooled coefficients do not uniquely determine a conformation or measure its energy.

These approaches provide a basis for comparing local geometric penalties with supervision that incorporates the positions and chemical features of more distant neighbours.

\section{Theoretical framework}\label{sec:theory}

The two applications of geometric scattering use different graphs. During ScattSBDD training, interatomic distances define a weighted graph on the predicted ligand. After bond reconstruction, the selection rule uses a covalent graph with chemically annotated atoms. Table~\ref{tab:wavelet-roles} summarises the scattering representations used at each stage.

We distinguish the diffusion timestep \(t\), which sets the noise level of the ligand, from the wavelet scale \(j\), which sets the range of signal propagation on its graph. At each sampled \(t\), the structural loss evaluates all four graph scales on the same clean-state estimate.

\subsection{Geometric scattering on molecular graphs}\label{sec:scattering}

\subsubsection{Ligand graph and atomic signals}
Let \(R\in\mathbb{R}^{n\times 3}\) contain the coordinates of the \(n\) ligand atoms, with position \(r_i\) for atom \(i\). Let \(F\in\mathbb{R}^{n\times d}\) contain scalar atomic features. For training, the projection in Section~\ref{sec:methods-training} maps each continuous atom-type estimate to seven standardised features (\(d=7\)).

Before bond reconstruction, an edge weight can be evaluated directly from distance. For a bandwidth \(\rho>0\) in the same units as \(R\), we define
\begin{equation}
 W_{ik}(R)=
 \begin{cases}
 \exp\!\bigl(-\|r_i-r_k\|_2^2/(2\rho^2)\bigr),&i\ne k,\\
 0,&i=k .
 \end{cases}
 \label{eq:gst-rbf}
\end{equation}
Each weight measures proximity. For example, consider atoms \(i,j,k\) with fixed distances \(a=\|r_i-r_j\|_2\), \(b=\|r_k-r_j\|_2\), and angle \(\theta=\angle ijk\). The law of cosines gives
\begin{equation}
 W_{ik}=\exp\!\left[-\,\frac{a^2+b^2-2ab\cos\theta}{2\rho^2}\right].
 \label{eq:angle-example}
\end{equation}
If \(a=b=\rho\), opening the angle from \(90^\circ\) to \(120^\circ\) changes \(W_{ik}\) from \(e^{-1}\) to \(e^{-3/2}\), even though the two adjacent distances stay fixed. A bend can therefore change the graph on which the atom-type signals are filtered. The eventual descriptor response depends on those signals and on pooling.

\subsubsection{Diffusion wavelets}
For degrees \(d_k=\sum_i W_{ik}\), let \(D_\delta=\operatorname{diag}(d_k+\delta)\), where \(\delta>0\) regularises the inverse degrees. Define a lazy, column-normalised graph diffusion operator and its wavelets by
\begin{align}
 P&=\tfrac12(I+WD_\delta^{-1}), \label{eq:gst-P}\\
 \Psi_0&=I-P, \qquad
 \Psi_j=P^{2^{j-1}}-P^{2^j},\qquad 1\le j<J . \label{eq:gst-filters}
\end{align}
We use row signals and multiply these matrices on the right. The first filter compares a node's feature with its value after one propagation step. At \(J=4\), the four filters are \(I-P,\ P-P^2,\ P^2-P^4,\ P^4-P^8\). Their sum telescopes to \(I-P^8\).

\begin{figure}[htbp]
 \centering
 \includegraphics[width=\linewidth]{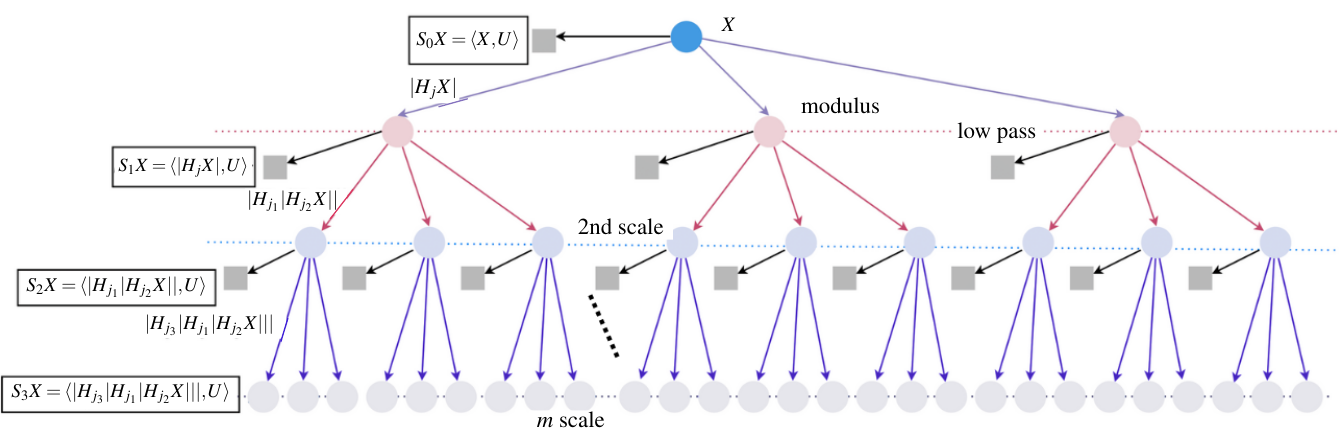}
 \caption{General scattering tree with three illustrative wavelet scales. The three branches at each node show how a wavelet \(H_j\) and a modulus yield successive scattering orders. Grey squares denote pooling with \(U\). The example extends through order three, as in Zoubir and Missaoui~\cite{zoubir2026geoscatt}. The primary ScattSBDD model uses four scales (\(J=4\)) and pools orders zero, one and two (\(L=3\)).}
 \label{fig:scattering-tree}
\end{figure}

Powers of a diffusion operator give a multiresolution description of a graph~\cite{coifman2006wavelets}, and their differences provide the filters used for geometric scattering~\cite{gao2019geometric,gama2019diffusion}. Both molecular routines implement the high-pass sign \(I-P\). Figure~\ref{fig:scattering-tree} illustrates the general scattering tree. Table~\ref{tab:wavelet-roles} gives the configuration used in each experiment.

\subsubsection{What a diffusion scale measures}
Consider the unregularised case on nodes of positive degree. Let \(D=\operatorname{diag}(d_i)\) and \(\mathcal L=I-D^{-1/2}WD^{-1/2}\). The walk \(P\) is similar to \(I-\mathcal L/2\), so a mode of the normalised Laplacian with eigenvalue \(\lambda\) has propagation factor \(\xi=1-\lambda/2\in[0,1]\). The corresponding filter gains are
\begin{equation}
 h_0(\xi)=1-\xi,\qquad
 h_j(\xi)=\xi^k(1-\xi^k),\quad k=2^{j-1},\ j\ge1 .
 \label{eq:diffusion-spectral-gain}
\end{equation}
The stationary mode has \(\xi=1\) and every gain vanishes there. For \(j\ge1\), the gain peaks when \(\xi^k=1/2\). Increasing \(j\) therefore shifts the peak toward more slowly varying graph signals. On a bond graph, successive powers mix features along longer bond walks. On the dense distance graph, even one step can connect any two atoms, and distance controls the weight of that connection.

The graph scale counts propagation steps. The bandwidth \(\rho\) sets the spatial scale in angstroms.

\subsubsection{Paths and pooled coefficients}
A path \(p=(j_1,\ldots,j_m)\) specifies the sequence of \(m\) wavelet filters. Starting with \(V_{\emptyset}=F^\top\), we append a scale \(j\) by
\begin{equation}
 V_{(p,j)}=|V_p\Psi_j|,\qquad
 S_{p,c,q}=\sum_{i=1}^{n}(V_p)_{ci}^{\,q},\quad 1\le q\le Q .
 \label{eq:gst-cascade}
\end{equation}
The modulus acts entrywise. It retains the magnitude of local responses before pooling and makes that magnitude available to the next filter.

Order zero summarises the input feature distribution. At order one, each channel measures variation at one diffusion scale. At order two, a second filter measures how the first response varies over another scale. The integer \(q\) specifies a raw moment of these responses. It is independent of the path length \(m\)~\cite{gao2019geometric}.

The figure uses column signals, so \(H_j=\Psi_j^\top\) in the row convention of Eq.~\eqref{eq:gst-cascade}. For \(U=\mathbf{1}_n/n\), mean pooling gives \(V_p U\). Our first raw moment equals \(n\) times this mean. Concatenating moments over all channels and ordered paths gives a descriptor \(\Phi_{\mathrm{geo}}(R,F)\) of dimension
\begin{equation}
 dQ\sum_{m=0}^{m_{\max}}J^m
 =7\cdot4\cdot(1+4+16)=588 .
 \label{eq:gst-size}
\end{equation}
Here \(J=4\), \(Q=4\), and \(m_{\max}=2\). Each of the 16 ordered pairs of scales contributes second-order coefficients, including repeated scales.

\subsubsection{Tight Hann wavelets on a reconstructed bond graph}
Let \(A\) be the symmetric binary bond adjacency of a reconstructed molecule \(M\), and \(D_M\) its degree matrix. The spectral construction begins with a normalised bond Laplacian. With degree regularisation \(\varepsilon_H=10^{-7}\), the routine for higher scattering orders uses
\begin{equation}
 B=(D_M+\varepsilon_H I)^{-1/2},\qquad
 \mathcal L_M=B(D_M-A)B=V\Lambda V^\top .
 \label{eq:hann-laplacian}
\end{equation}
The columns of \(V\) form an orthonormal graph Fourier basis. A Hann window \(g_j\) defines \(H_j^{\rm H}=Vg_j(\Lambda)V^\top\), where \(g_j(\Lambda)\) is diagonal. Thus \(H_j^{\rm H}f\) weights each Fourier coefficient of an atomic signal \(f\) by the window evaluated at its eigenvalue. Translated Hann windows select overlapping portions of this spectrum~\cite{shuman2015frames,zoubir2026geoscatt}.

The spectral bank available in the optimisation routine has \(J_H=4\) windows and overlap parameter \(r=3\). For a nondegenerate spectral span, let \(\omega(\lambda)=\log(\lambda+\varepsilon_H)\), \(a=\omega(\lambda_{\max})/(J_H+1-r)>0\), and \(w=ra\). With the phase convention of the routine, its translated windows and complementary low-pass response are
\begin{align}
 b_w(u)&=\tfrac12[1+\cos(2\pi u/w+0.5)]\,
             \mathbf 1_{\{-w\le u<0\}}, \nonumber\\
 g_j(\lambda)&=b_w\!\bigl(\omega(\lambda)-ja\bigr),
          \quad 1\le j<J_H, \nonumber\\
 g_0(\lambda)&=\left[\tfrac{3r}{8}-
                 \sum_{j=1}^{J_H-1}g_j(\lambda)^2\right]_{+}^{1/2},
 \qquad [v]_+=\max(v,0).
 \label{eq:tight-hann-bank}
\end{align}
The meaning of \emph{tight} can be checked on each eigenvalue. If the squared window responses sum to the same constant \(C\), orthogonality of \(V\) gives \(\sum_j\|H_j^{\rm H}f\|_2^2=C\|f\|_2^2\) for every atomic signal \(f\). The complement in Eq.~\eqref{eq:tight-hann-bank} supplies the missing energy up to \(C=3r/8\) when the band-pass sum is at most \(C\)~\cite{shuman2015frames}. This identity concerns the full linear filter bank, before modulus, pooling, and descriptor compression.

\subsubsection{Which Hann coefficients reach the optimiser}
Write \(x_c\in\mathbb R^n\) for the standardised values of chemical channel \(c\) on the reconstructed atoms. The Hann branch first stores \(s_{\emptyset,c}=\mathbf1_n^\top x_c/n\). Each further layer would store means of wavelet moduli such as \(s_{j,c}=\mathbf1_n^\top|H_j^{\rm H}x_c|/n\). The optimiser averages the stored path coefficients separately for each channel. With \(L_H\) counting the input layer, its channel output at the first two possible depths is therefore
\begin{equation}
 u_c^{(1)}=s_{\emptyset,c},\qquad
 u_c^{(2)}=\frac{s_{\emptyset,c}+\sum_{j=0}^{J_H-1}s_{j,c}}{1+J_H}.
 \label{eq:hann-depth}
\end{equation}
The selection study uses \(L_H=1\). Its seven entries are channel means, computed before spectral filtering. The companion diffusion branch supplies the multiscale coefficients on the bond graph. Thus all scale-dependent information in the implemented selection score comes from the diffusion branch.

\begin{table}[htbp]
\caption{Scattering representations for ScattSBDD (L3) and the separate selection study. \(J\) counts scales, \(L\) counts layers including the input, and \(Q\) counts pooled moments. The two selection branches together yield 595 features.}
\label{tab:wavelet-roles}
\centering\small
\begin{tabular*}{\linewidth}{@{\extracolsep{\fill}}llllr@{}}
\toprule
\thd{Stage} & \thd{Graph} & \thd{Filter} & \thd{Readout} & \thd{Features} \\
\midrule
Training (L3) & Distances & Diffusion & \(J=4,\ L=3,\ Q=4\) & 588 \\
Selection & Bonds & Hann input & \(L_H=1\), mean & 7 \\
Selection & Bonds & Diffusion & \(J=4,\ L=3,\ Q=4\) & 588 \\
\bottomrule
\end{tabular*}
\end{table}

\subsubsection{Symmetry and response to perturbations}
For an atom permutation \(\Pi\), an orthogonal \(3\times3\) matrix \(O\), and a translation \(b\in\mathbb{R}^3\),
\begin{equation}
 \Phi_{\mathrm{geo}}(\Pi R O^\top+\mathbf{1}_n b^\top,\Pi F)
 =\Phi_{\mathrm{geo}}(R,F).
 \label{eq:gst-invariance}
\end{equation}
Indeed, rigid motion preserves all distances, and atom relabelling gives \(P'=\Pi P\Pi^\top\). The same conjugation holds for each polynomial \(\Psi_j\). The modulus commutes with relabelling, so \(V'_p=V_p\Pi^\top\) at every order. Summing over atoms proves Eq.~\eqref{eq:gst-invariance}. Mirror-image configurations with identical atomic features consequently receive the same distance-based descriptor. The denoiser handles reflection sensitivity separately (Section~\ref{sec:methods-training}).

Diffusion-scattering stability results motivate bounding the effect of coordinate perturbations~\cite{gama2019diffusion,gama2019stability}. For the distance graph above, compare two ligands with the same indexed atoms, bounded standardised features, and regularised degrees at least \(d_*>0\). Let \(\Delta_R=\max_i\|r_i-r_i'\|_2\). The Gaussian weight has maximum slope \(1/(\rho\sqrt e)\) as a function of displacement, giving \(\|W-W'\|_1\le 2(n-1)\Delta_R/(\rho\sqrt e)\) in the induced matrix \(1\)-norm.

Normalising a nonnegative column by its regularised degree changes its difference by at most a factor \(2/d_*\). With the factor \(1/2\) in Eq.~\eqref{eq:gst-P}, this yields
\begin{equation}
 \|P-P'\|_1\le \frac{2(n-1)}{d_*\rho\sqrt e}\Delta_R,\qquad
 \|P^k-(P')^k\|_1\le k\|P-P'\|_1 .
 \label{eq:gst-stability}
\end{equation}
The second inequality follows by expanding the difference of powers and using \(\|P\|_1,\|P'\|_1\le 1\), since the regularised column sums are at most one. Each modulus is nonexpansive. Each power \(u^q\) is Lipschitz on a bounded interval. Composing these operations along finitely many paths gives
\(\|\Phi_{\mathrm{geo}}(R,F)-\Phi_{\mathrm{geo}}(R',F')\|_2
 \le C_R\Delta_R+C_F\|F-F'\|_{\max}\),
where \(\|\cdot\|_{\max}\) is the largest absolute entry. The constants depend on graph size, bandwidth, lower degree bound, feature bound, and the filter and moment configuration. This result concerns the projected features \(F\) at fixed atom count. Chemical validity and agreement of the generated bond distributions are assessed empirically.

\Needspace{7\baselineskip}
\subsection{Equivariant diffusion models for ligand generation}\label{sec:diffusion}

\subsubsection{State and forward noising}
Let \(H\in\{0,1\}^{n\times K}\) encode the types of the ligand atoms, and let \(\mathcal C\) describe the protein pocket through coordinates and node attributes. Conditioned on ligand size, the generation problem is to model \(p_\theta(R,H\mid\mathcal C)\). Write \(Z_\star\) for the clean state obtained by concatenating the scaled coordinates and atom-type channels. Although \(H\) is categorical at the molecular endpoints, its noisy representation is continuous.

Following the denoising diffusion formulation of Ho et al.~\cite{ho2020ddpm} and its molecular extensions~\cite{hoogeboom2022edm,schneuing2024diffsbdd}, the variance-preserving forward marginal is
\begin{equation}
 Z_t=\alpha_t Z_\star+\sigma_t\epsilon,\qquad
 \epsilon\sim\mathcal N(0,I),\qquad \alpha_t^2+\sigma_t^2=1.
 \label{eq:ddpm-marginal}
\end{equation}
The signal-to-noise ratio \(\alpha_t^2/\sigma_t^2\) decreases as \(t\) runs from the data end toward \(T\). For small terminal signal strength \(\alpha_T\), the forward marginal approaches a standard Gaussian. For \(s<t\) with \(\alpha_s>0\), define
\begin{equation}
 a_{t\mid s}=\alpha_t/\alpha_s,\qquad
 v_{t\mid s}=\sigma_t^2-a_{t\mid s}^2\sigma_s^2, \qquad
 q(Z_t\mid Z_s)=\mathcal N(a_{t\mid s}Z_s,v_{t\mid s}I).
 \label{eq:ddpm-forward-step}
\end{equation}
The identity covariance refers to the chosen representation. For coordinates in a centred subspace it is the identity on that subspace. A common shift of ligand and pocket preserves their relative positions.

\subsubsection{Reverse process and pocket conditioning}
For direct conditioning, the network observes the pocket at every denoising step. The joint DiffSBDD variant instead learns a distribution over ligand--pocket pairs and conditions on the target pocket by inpainting during sampling~\cite{schneuing2024diffsbdd}. We express the reverse transitions in the direct conditional notation. The estimate of the clean ligand computed from the noise predictor is
\begin{equation}
 \widehat\epsilon=\epsilon_\theta(Z_t,t,\mathcal C),\qquad
 \widehat Z_\star=\frac{Z_t-\sigma_t\widehat\epsilon}{\alpha_t},
 \qquad\alpha_t>0 .
 \label{eq:clean-estimate}
\end{equation}
For \(\sigma_t>0\), Gaussian conditioning in Eqs.~\eqref{eq:ddpm-marginal}--\eqref{eq:ddpm-forward-step} gives an exact posterior for \(Z_s\) when \(Z_\star\) is known. Replacing \(Z_\star\) by \(\widehat Z_\star\) in its mean gives the learned reverse step
\begin{align}
 p_\theta(Z_s\mid Z_t,\mathcal C)
   &=\mathcal N(\mu_\theta,\widetilde v_{t\mid s}I), \nonumber\\
 \mu_\theta
   &=\frac{a_{t\mid s}\sigma_s^2}{\sigma_t^2}Z_t
     +\frac{\alpha_s v_{t\mid s}}{\sigma_t^2}\widehat Z_\star,
 \qquad
 \widetilde v_{t\mid s}=\frac{\sigma_s^2v_{t\mid s}}{\sigma_t^2}.
 \label{eq:ddpm-reverse}
\end{align}
Starting from \(p(Z_T)=\mathcal N(0,I)\), the adjacent reverse transitions define the generative Markov chain
\begin{equation}
 p_\theta(Z_{0:T}\mid\mathcal C)
 =p(Z_T)\prod_{t=1}^{T}p_\theta(Z_{t-1}\mid Z_t,\mathcal C).
 \label{eq:reverse-chain}
\end{equation}
The terminal denoising output is decoded into coordinates and atom types. Covalent bonds are reconstructed from the resulting point cloud~\cite{schneuing2024diffsbdd}.

For a proper rotation \(O\in SO(3)\) and translation \(b\), define \(gR=RO^\top+\mathbf1_n b^\top\) and apply the same motion to the pocket coordinates in \(g\mathcal C\). DiffSBDD is designed to satisfy
\begin{equation}
 p_\theta(gR,H\mid g\mathcal C)=p_\theta(R,H\mid\mathcal C).
 \label{eq:diff-equivariance}
\end{equation}
The denoiser's coordinate updates transform with the system, while its atom-type outputs transform as scalars under rotations. In the reflection-sensitive architecture, a cross product of centred coordinate vectors changes parity under a mirror transformation, allowing the denoiser to distinguish chiral environments~\cite{schneuing2024diffsbdd}. The scalar GST penalty in Eq.~\eqref{eq:gst-invariance} is compatible with proper rotations and translations.

ScattSBDD uses two graphs. The DiffSBDD denoiser exchanges messages between ligand and pocket nodes. A typical edge message is a learned function of both node states, their squared separation, and an edge attribute. Messages along ligand--pocket edges therefore convey information about placement within the pocket~\cite{schneuing2024diffsbdd}.

The scattering graph in Eq.~\eqref{eq:gst-rbf} is rebuilt from the ligand part of \(\widehat Z_\star\) after noise prediction. A motion of the entire ligand relative to the pocket can change the denoiser's messages while preserving every intraligand scattering coefficient. A deformation of the ligand can change both.

\subsubsection{ScattSBDD training objective}
In the simplified noise-prediction formulation, the denoising objective is
\begin{equation}
 \mathcal L_{\mathrm{simple}}(\theta)
 =\tfrac12\,\mathbb E_{Z_\star,\mathcal C,t,\epsilon}
 \bigl[\|\epsilon-\epsilon_\theta(Z_t,t,\mathcal C)\|_F^2\bigr].
 \label{eq:ddpm-training}
\end{equation}
The variational formulation uses timestep weights and endpoint terms~\cite{ho2020ddpm,schneuing2024diffsbdd}. We denote the baseline DiffSBDD loss by \(\mathcal L_{\mathrm{diff}}\). Let \((\widehat R,\widehat F)\) and \((R,F)\) denote the predicted and reference coordinates and atomic signals, respectively. ScattSBDD compares the normalised descriptors and adds the resulting discrepancy to the diffusion objective.
\begin{align}
 N_\eta(z)&=\frac{z}{\|z\|_2+\eta},\quad \eta>0,\nonumber\\
 \ell_{\mathrm{GST}}
 &=\left\|N_\eta\!\left(\Phi_{\mathrm{geo}}(\widehat R,\widehat F)\right)
       -N_\eta\!\left(\Phi_{\mathrm{geo}}(R,F)\right)\right\|_2^2,\label{eq:gst-loss}\\
 \mathcal L_{\mathrm{train}}
 &=\mathcal L_{\mathrm{diff}}+
   \mathbb E\!\left[\lambda(t)\,\ell_{\mathrm{GST}}\right],\qquad \lambda(t)\ge 0 .
 \label{eq:total-loss}
\end{align}
Since \(\|N_\eta(z)\|_2\le1\), the per-ligand penalty lies in \([0,4]\). The graph passes gradients to coordinates through
\(\nabla_{r_i}W_{ik}=-W_{ik}(r_i-r_k)/\rho^2\).
Moreover, Eqs.~\eqref{eq:ddpm-marginal} and~\eqref{eq:clean-estimate} imply
\begin{equation}
 \widehat Z_\star-Z_\star
   =(\sigma_t/\alpha_t)(\epsilon-\widehat\epsilon).
 \label{eq:noise-amplification}
\end{equation}
Thus the same noise-prediction error gives a larger error in the estimated clean state at lower signal-to-noise ratios. This amplification motivates the decreasing weight \(\lambda(t)\) used in Section~\ref{sec:methods-training}. The spatial bandwidth \(\rho\) in Eq.~\eqref{eq:gst-rbf} remains fixed as the generative noise level changes.

\Needspace{37\baselineskip}

\par\medskip
\refstepcounter{scattprop}\label{prop:typed}
\noindent{\bfseries Proposition~\thescattprop. Scale-dependent discrimination at equal pairwise-distance loss.}\par
\noindent\emph{Under fixed atom correspondence, two predictions can have the same mean squared coordinate error and the same sum of squared pairwise-distance errors, yet different GST losses in Eq.~\eqref{eq:gst-loss}. The distinction can depend on the wavelet scale.}

\smallskip
\noindent\textit{Proof.} Place eight atoms at \(r_{ijk}=(ia,ja,kb)\), with \(i,j,k\in\{0,1\}\), \(a=\rho\sqrt{2\log 3}\) and \(b=\rho\sqrt{2\log 2}\). Assign the two values of \(i\) distinct standardised atom-type vectors. Keep each indexed atom's identity fixed. With \(\oplus\) denoting addition modulo two, define
\[
 \widehat r^{\,A}_{ijk}=(ia,(i\oplus j)a,kb),\qquad
 \widehat r^{\,B}_{ijk}=((i\oplus j)a,ja,kb).
\]
\begingroup
\centering
\begin{tikzpicture}[x=1cm,y=1cm,font=\small]
\foreach \off/\sc/\lab in {0/0/Reference,5/1/{A\enspace Same-type exchange},10/2/{B\enspace Different-type exchange}}{
  \begin{scope}[shift={(\off,0)}]
  \node[font=\small\mdseries,text=black] at (0.55,1.5) {\lab};
  \draw[line width=.65pt,color=ink!41] (0,0) rectangle (1.10,1.10);
  \foreach \i in {0,1}{\foreach \j in {0,1}{
   \pgfmathtruncatemacro{\bit}{(\sc==2) ? (\i==\j) : (\i==0)}
   \ifnum\bit=1
     \draw[draw=ink,fill=deepteal,line width=.75pt] (1.1*\i,1.1*\j) circle (4.25pt);
   \else
     \draw[draw=copper,fill=white,line width=1.25pt] (1.1*\i,1.1*\j) circle (4.05pt);
   \fi
  }}
  \ifnum\sc=1 \draw[<->,>=stealth,line width=1pt,color=ink] (1.1,.21)--(1.1,.89);\fi
  \ifnum\sc=2 \draw[<->,>=stealth,line width=1pt,color=ink] (.21,1.10)--(.89,1.10);\fi
  \end{scope}}
\end{tikzpicture}\par
\vspace{1pt}
{\footnotesize Each diagram shows one \(k\)-slice. The same exchange occurs in both slices. Filled and open circles denote the two types.\par}
\endgroup
\smallskip

Both predictions move four atoms by \(a\). Interchanging the first two axes and relabelling \(i,j\) maps the reference and A to the reference and B for the distance calculation. Thus both predictions have the same multiset of pairs \((d_{pq},\widehat d_{pq})\) and the same positive loss
\(\mathcal L_{\rm dist}=\sum_{p<q}(\widehat d_{pq}-d_{pq})^2\).
A preserves the typed point cloud, so its GST loss is zero by Eq.~\eqref{eq:gst-invariance}.

In spatial site order, the reference and A have the type pattern \(u_{ijk}=(-1)^i\), while B has \(v_{ijk}=(-1)^{i+j}\). Write \(K(s)=\left(\begin{smallmatrix}1&s\\s&1\end{smallmatrix}\right)\). Equation~\eqref{eq:gst-rbf} gives the same site graph in all three cases,
\[
 W=K(1/3)\otimes K(1/3)\otimes K(1/2)-I,\qquad
 d=5/3,\quad Wu=u/3,\quad Wv=-v/3.
\]
Since the degree \(d\) is constant, \(P=(I+W/(d+\delta))/2\) is symmetric. Its eigenvalues on \(u\) and \(v\), respectively, are \(\xi_\pm=\tfrac12(1\pm1/(5+3\delta))\).

Every feature channel has the form \(m\mathbf1+cw\), where \(w=u\) or \(v\). Since \(\xi_++\xi_-=1\), the gain of \(\Psi_1=P-P^2\) is the same on both patterns. The constant signal is also an eigenvector. Thus filtering gives \(\alpha\mathbf1+\beta w\) with the same \(\alpha,\beta\) in both cases.

The modulus preserves this form because \(w\) takes only the values \(+1\) and \(-1\), each four times. By induction, every path using only \(\Psi_1\) gives identical pooled moments for the two patterns.

Choose a channel with \(c\ne0\). For \(\Psi_0=I-P\), let \(S(w)=\|(I-P)(m\mathbf1+cw)\|_2^2\). Both patterns are orthogonal to \(\mathbf1\), so the constant terms cancel and
\[
 S(v)-S(u)=8c^2\big[(1-\xi_-)^2-(1-\xi_+)^2\big]
          =\frac{8c^2}{5+3\delta}>0 .
\]
The descriptors share a nonzero second moment at order zero and differ at order one. They cannot be proportional and remain distinct after normalisation. Hence
\(\mathcal L_{\rm dist}^{A}=\mathcal L_{\rm dist}^{B}\) and
\(\ell_{\rm GST}^{A}=0<\ell_{\rm GST}^{B}\). \hfill\(\square\)

\smallskip
\noindent\textbf{Remark 1.} The unweighted distance losses agree. The sum of Gaussian weights over unordered same-type pairs is \(4\) in A and \(8/3\) in B (Supplementary Table~S5).

\smallskip
\noindent\textbf{Remark 2.} The filter \(I-P\) alone separates these configurations. The example shows why scale choice matters. Whether four scales improve generation over a single scale is an empirical question.

\smallskip
\noindent\textbf{Corollary 1.} The separation by \(I-P\) holds for all \(a,b,\rho>0\). Set \(s=e^{-a^2/(2\rho^2)}\) and \(t=e^{-b^2/(2\rho^2)}\). Let \(\xi_u,\xi_v\) denote the eigenvalues of \(P\) on \(u,v\). The same factorisation gives \(d=(1+s)^2(1+t)-1\) and \(\xi_u-\xi_v=s(1-s)(1+t)/(d+\delta)>0\). Since \(\xi_v<\xi_u<1\), we still have \(S(v)>S(u)\). Equality of the gains of \(P-P^2\) requires \(\xi_u+\xi_v=1\).

\Needspace{6\baselineskip}
\subsubsection{How a wavelet discrepancy trains the denoiser}
Let \(\mathcal S(Z)\) denote the complete operation that undoes model scaling, projects atom types, constructs the distance graph, applies the diffusion-wavelet cascade, and normalises the 588 coefficients. Let \(J_{\mathcal S}\) be its Jacobian with respect to the concatenated state, using vectorized coordinates and features. At a differentiability point of the finite cascade, the chain rule gives
\begin{equation}
 \nabla_{\widehat\epsilon}\ell_{\mathrm{GST}}
 =-2\,\frac{\sigma_t}{\alpha_t}\,
   J_{\mathcal S}(\widehat Z_\star)^\top
   \bigl[\mathcal S(\widehat Z_\star)-\mathcal S(Z_\star)\bigr].
 \label{eq:gst-backprop}
\end{equation}
Equation~\eqref{eq:gst-backprop} shows how the scattering loss in ScattSBDD updates the denoiser. A change in a predicted interatomic distance alters its Gaussian edge weight, the degree normalisation, and the propagation of the atomic signals. A change in an atom-type estimate also alters the signal being propagated. The mismatch after pooling returns through both routes to the same noise predictor.

For a small clean-state error \(\Delta\) at fixed atom count, the leading squared discrepancy is \(\|J_{\mathcal S}(Z_\star)\Delta\|_2^2\). Consequently, coordinate errors of equal Euclidean magnitude can receive different structural penalties. An infinitesimal rigid motion contributes zero by Eq.~\eqref{eq:gst-invariance}, while the angle deformation in Eq.~\eqref{eq:angle-example} can alter the descriptor.

\subsubsection{Partial diffusion proposes the next population}
DiffSBDD extends generative diffusion to iterative search by partially noising a parent and denoising it in the target pocket~\cite{schneuing2024diffsbdd}. Write \(z\) for the parent's encoded state and \(\tau<T\) for the chosen diversification time. In conditional notation, the proposal kernel for a new clean state \(z'\) is
\begin{equation}
 K_{\theta,\tau}(z'\mid z,\mathcal C)
 =\int p_\theta(z'\mid z_\tau,\mathcal C)\,
          q(z_\tau\mid z)\,\mathrm dz_\tau ,
 \label{eq:diversification-kernel}
\end{equation}
where the first factor composes the learned reverse transitions and the second partially noises the parent. The expected contribution of the parent to the forward mean is \(\alpha_\tau z\). Thus \(\tau\) controls how much of the parent survives in the starting state of this new reverse trajectory.

The optimiser decodes the resulting coordinates and atom types, reconstructs bonds, and processes the proposed molecules. The scattering score is evaluated on candidates that pass this processing.

\subsubsection{Tight Hann and diffusion readouts in the selection score}
Let \(X_M\in\mathbb R^{n\times7}\) contain the standardised atomic number, formal charge, hybridisation, hydrogen count, aromaticity, mass, and valence of the reconstructed atoms. The same channel scaling is used for the reference and every candidate. Let \(u(M)=X_M^\top\mathbf 1_n/n\) be the configured Tight Hann readout from Eq.~\eqref{eq:hann-depth}.

Let \(d(M)\in\mathbb R^{588}\) collect the moments in Eq.~\eqref{eq:gst-cascade} on the binary bond graph. For this second block the walk is \(P_M=(I+AD_M^\dagger)/2\), where the inverse degree is set to zero on isolated nodes. The score uses
\begin{equation}
 \Phi_{\mathrm{bond}}(M)=
 \begin{bmatrix} N_{\eta_o}(u(M))\\ N_{\eta_o}(d(M))\end{bmatrix}
 \in\mathbb R^{595},\qquad \eta_o=10^{-12}.
 \label{eq:bond-descriptor}
\end{equation}
The seven channel means equal the first raw order-zero moments in \(d(M)\) divided by \(n\). Giving them their own normalised block weights average chemical composition explicitly in the comparison. The other block also measures how these attributes vary along bond walks. Two atom arrangements can have identical channel means and different filtered responses. Changing only conformer coordinates leaves both blocks unchanged at fixed connectivity and atom attributes.

When both blocks have norms well above \(\eta_o\), their normalised lengths approach one. The cosine between two concatenated descriptors then approaches the arithmetic mean of the two blockwise cosines. Thus the seven composition entries can influence the ranking alongside the 588 scattering entries. This interpretation follows from block normalisation and does not depend on the number of entries in either block.

For nonzero descriptors of a candidate \(M\) and the reference ligand \(M_0\), let
\begin{align}
 s_{\mathrm{GST}}(M)
   &=\tfrac12\!\left[1+
     \cos\!\left(\Phi_{\mathrm{bond}}(M),\Phi_{\mathrm{bond}}(M_0)\right)\right],
 \nonumber\\
 J_\beta(M)
   &=\beta\,a(M)+(1-\beta)s_{\mathrm{GST}}(M),\qquad 0\le\beta\le1 .
 \label{eq:selection}
\end{align}
Here \(a\) is the synthetic accessibility reward~\cite{ertl2009sa}. The weight \(\beta\) determines its contribution relative to structural similarity. Ranking affects the next generation through the choice of parents in Eq.~\eqref{eq:diversification-kernel} and requires no gradient through bond reconstruction.

For matched search budgets, the relevant outcomes are \(N_{\mathrm{valid}}/N_{\mathrm{attempted}}\) and \(N_{\mathrm{valid}}/T_{\mathrm{wall}}\), including failed reconstructions in the attempt count and scoring in the elapsed time. A comparison of the \(L_H=1\) configuration with an otherwise matched \(L_H=2\) configuration would isolate the contribution of filtered Hann responses to this search.

\Needspace{9\baselineskip}
\section{Methods}\label{sec:methods}

ScattSBDD uses the native ligand of each complex as the training reference. In the separate optimisation study, each candidate is compared with the same starting ligand throughout the search.

\subsection{ScattSBDD for pocket-conditioned ligand generation}\label{sec:methods-training}

For the primary ScattSBDD model, we adopted four diffusion wavelet scales (\(J=4\)) and three scattering layers (\(L=3\)) from GeoScatt-GNN~\cite{zoubir2026geoscatt}. In that study, an energy-based grid search on molecular graphs for mutagenicity prediction yielded a normalised scattering energy of \(0.932\) for the 588-coefficient representation. Here we test whether that configuration transfers to ligand generation.

The labels ScattSBDD (L3) and ScattSBDD (L4) denote three and four scattering layers, respectively, counting the input layer. L3 includes orders zero through two, and L4 additionally includes order three. Depth is distinct from the number of wavelet scales and the number of message-passing layers in the denoiser. Unless otherwise stated, the training loss below describes L3.

\subsubsection{Conditional molecular representation and graph construction}
In the conditional DiffSBDD model~\cite{schneuing2024diffsbdd}, we represent the fixed pocket by the coordinates \(R_P\) and atom types \(H_P\) of its \(m\) atoms. The number \(n\) of ligand atoms is supplied or sampled separately and remains fixed throughout a trajectory.

Separate encoders map ligand and pocket attributes to a shared feature space. Both checkpoints specify a 4~\AA{} cutoff for pocket--pocket edges and a 7~\AA{} cutoff for ligand--pocket edges. The ligand--ligand cutoff is unset. These message-passing edges can connect atoms without a covalent bond.

\subsubsection{SE(3)-equivariant denoising network}
At layer $l$, let $v_i^l$ denote the latent scalar features and $r_i^l$ the position of node $i$. For a neighbouring node $j$, define $d_{ij}=\|r_i^l-r_j^l\|_2$ and let $a_{ij}$ denote the edge attributes. The message-passing mechanism of the original DiffSBDD architecture can be written as
\begin{align}
 m_{ij}^l&=\phi_e(v_i^l,v_j^l,d_{ij}^2,a_{ij}),\\
 w_{ij}^l&=\phi_{\rm att}(m_{ij}^l),\\
 v_i^{l+1}&=\phi_h\left(v_i^l,\sum_{j\in\mathcal N(i)}w_{ij}^l m_{ij}^l\right).
\end{align}
The functions $\phi$ are learned multilayer perceptrons. The coordinate update additionally uses a reflection-sensitive term. With $c^l$ the centroid of the nodes and $u_{ij}^l=(r_i^l-c^l)\times(r_j^l-c^l)$, the update for ligand nodes has the form
\begin{align}
 r_i^{l+1}=r_i^l+\sum_{j\in\mathcal N(i)}\left[
 \frac{r_i^l-r_j^l}{d_{ij}+1}\phi_x^d(v_i^l,v_j^l,d_{ij}^2,a_{ij})
 +\frac{u_{ij}^l}{\|u_{ij}^l\|_2+1}\phi_x^\times(v_i^l,v_j^l,d_{ij}^2,a_{ij})\right].
\end{align}
Pocket coordinates are not updated. Under a proper rotation both vector terms rotate consistently. Under reflection the cross product acquires an additional parity sign. This permits reflection sensitivity, although it does not guarantee correct stereochemistry in every generated molecule.

The final ligand outputs parameterise coordinate and atom-feature noise. ScattSBDD retains the DiffSBDD architecture and applies the scattering loss to the denoiser's output. The message-passing blocks remain unchanged.

\subsubsection{Structural supervision from a single denoising step}
For each complex \(b\), we retain the native ligand coordinates \(R_b\) in angstroms and its one-hot atom-type matrix \(H_b\) before input scaling. We sample a diffusion time \(t_b\), perturb the scaled coordinates and type channels according to Eq.~\eqref{eq:ddpm-marginal}, and keep the pocket fixed.

A single DiffSBDD forward pass~\cite{schneuing2024diffsbdd} supplies both the noise prediction for the diffusion loss and the clean-state estimate obtained from Eq.~\eqref{eq:clean-estimate} (\hyperlink{gst-panels}{Figure~\ref*{fig:gstworkflow}A}).

We take its ligand rows and split the coordinate channels from the atom-type channels. If \(s_x\) and \(s_h\) are the coordinate and type scale factors and \(b_h\) is the type offset used by the diffusion model, the quantities passed to scattering are
\begin{equation}
 \widehat R_b=s_x\widehat Z_{\star,b}^{\,x},\qquad
 \widehat H_b=s_h\widehat Z_{\star,b}^{\,h}+b_h .
 \label{eq:method-unscale}
\end{equation}
This inverse transformation matters because the graph bandwidth is specified in angstroms and the atom-type projection expects continuous estimates on the one-hot scale. Translating a centred ligand back to its original position is unnecessary for evaluating intraligand distances.

All complexes share the denoising network, but each ligand contributes its own prediction--reference pair. A molecule index separates the atoms in a batch. When virtual atoms are present, their reference labels define a mask that we apply identically to both members of the pair.

\subsubsection{Converting continuous type estimates into atomic signals}
The model can assign a negative value to a type channel or distribute mass over several elements at an intermediate noise level. A hard element assignment would discard this uncertainty and interrupt the gradient through atom identity. For a predicted row \(h\), we set \(u_k=\max(h_k,0)\), \(m=\sum_k u_k\), and define
\begin{equation}
 \pi_k(h)=
 \begin{cases}
  u_k/m, &m>10^{-8},\\
  \exp(h_k)/\sum_\ell\exp(h_\ell), &m\leq10^{-8}.
 \end{cases}
 \label{eq:method-typeprojection}
\end{equation}
Let \(E\) contain one seven-component prototype for each supported element in the model's decoder order. An atom's signal is the weighted average \(\pi(h)E\). For a reference atom we use its one-hot row directly, so an exact type prediction selects the same prototype on both sides.

The channels encode atomic number, formal-charge proxy, hybridisation proxy, attached-hydrogen proxy, aromaticity proxy, atomic mass, and valence proxy. An element-only representation cannot distinguish, for example, an aromatic carbon from an aliphatic carbon by its type row alone. In the implemented prototypes, formal charge and the aromaticity flag are zero for every element.

We apply the same fixed channel means and standard deviations to both sets of signals, using \(10^{-8}\) in the denominator. This keeps a change of element in the prediction on the same scale as that element in the target.

\subsubsection{Computing one descriptor per ligand}
\begin{figure}[!t]
\centering
\hypertarget{gst-panels}{}%
\includegraphics[width=\linewidth]{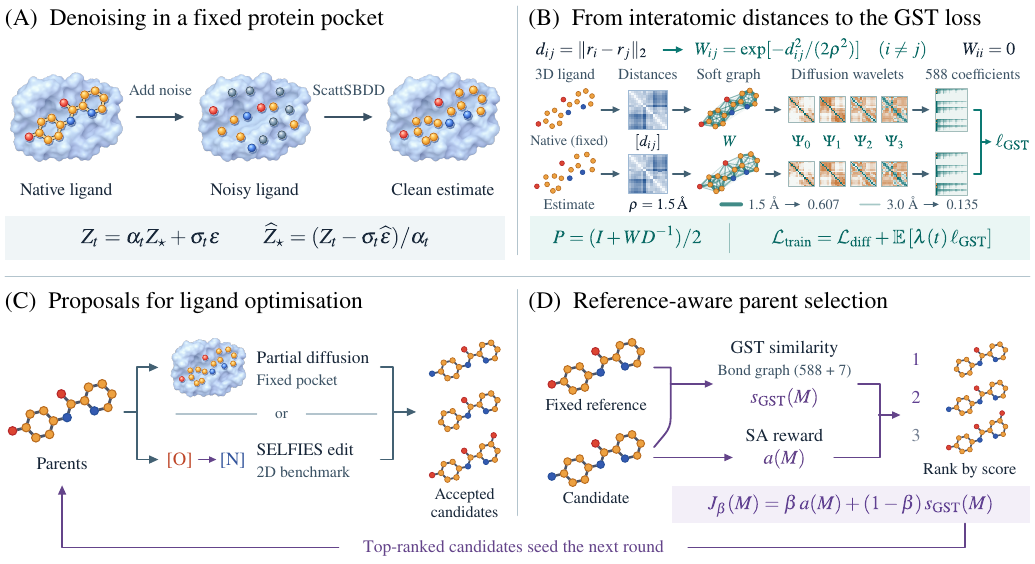}

\caption[ScattSBDD training and reference-guided ligand selection]{%
(A) The denoiser estimates the clean ligand in a fixed pocket.
(B) Gaussian graphs of the estimate and native ligand yield 588 scattering coefficients each. Only the estimate receives gradients from the normalised descriptor loss.
(C) Partial diffusion proposes ligands in a pocket. The separate two-dimensional benchmark uses SELFIES edits.
(D) Scattering similarity to the starting ligand and synthetic accessibility determine parent selection. The structures and rankings are illustrative.}

\label{fig:gstworkflow}
\end{figure}

We build separate graphs from \(\widehat R_b\) and \(R_b\) using Eq.~\eqref{eq:gst-rbf} (\hyperlink{gst-panels}{Figure~\ref*{fig:gstworkflow}B}). Reusing the reference graph for both ligands would eliminate the dependence of the predicted edge weights on the denoised coordinates.

We use the default bandwidth \(\rho=1.5\)~\AA{} and degree offset \(\delta=10^{-7}\) to compute the operator and filters separately for each graph (Eqs.~\eqref{eq:gst-P} and~\eqref{eq:gst-filters}). The implementation uses matrix powers, avoiding differentiation through eigenvectors at repeated eigenvalues.

For each of the seven feature channels, we pool the first four raw moments along the paths in Eq.~\eqref{eq:gst-cascade}~\cite{gao2019geometric,gama2019diffusion}. Orders zero, one and two contribute 28, 112 and 448 coefficients, respectively.

Odd moments at order zero retain the sign of the input contributions. At higher orders, the modulus makes the responses nonnegative. We concatenate all three orders before normalisation. Each ligand thus contributes a fixed-length vector, even when atom counts vary within a batch.

\subsubsection{Training objective and checkpoint selection}
For each ligand \(b\), we evaluate the loss \(\ell_{\mathrm{GST},b}\) in Eq.~\eqref{eq:gst-loss} with \(\eta=10^{-8}\). We detach the reference descriptor and retain gradients through the predicted descriptor. For \(B\) complexes, the batch estimate of Eq.~\eqref{eq:total-loss} is
\begin{equation}
 \mathcal L_{\mathrm{batch}}
   =\frac{1}{B}\sum_{b=1}^{B}
      \left(\mathcal L_{\mathrm{diff},b}+\lambda(t_b)\ell_{\mathrm{GST},b}\right).
 \label{eq:method-gst-batch}
\end{equation}
Here \(\mathcal L_{\mathrm{diff},b}\) includes the denoising, endpoint and prior terms of the DiffSBDD objective. Each complex contributes once, irrespective of ligand size.

The documented ScattSBDD (L3) configuration uses \(J=4\), \(Q=4\), \(L=3\) and \(\rho=1.5\)~\AA{}. During \(L_2\) training, the linear schedule \(\lambda(t_b)=0.01(1-t_b/T)\) assigns a maximum weight of \(0.01\) at \(t_b=0\) and downweights high-noise estimates (Eq.~\eqref{eq:noise-amplification}).

We compute the scattering branch in at least 32-bit floating point, including the matrix powers and fourth moments. The filters introduce no trainable parameters. At inference, the reverse transitions in Eq.~\eqref{eq:ddpm-reverse} generate ligands without a reference descriptor. Atom-type decoding and bond reconstruction follow sampling.

Both denoisers use six equivariant blocks, 192 hidden features and 500 diffusion steps with the same polynomial noise schedule. All 143 tensor names and shapes match. Of the 46 shared configuration fields, only the output directory differs. Seven additional fields configure GST in ScattSBDD (Supplementary Table~S3).

Both models used AdamW with AMSGrad, a learning rate of \(5\times10^{-4}\), weight decay of \(10^{-12}\) and a batch size of 32 per data loader. GST enters the training loss only. Both checkpoint callbacks minimise the underlying diffusion validation loss (\texttt{loss/val}) and save a separate recovery state.

DiffSBDD reached its selected validation minimum at epoch 562 (19,142 updates) and ScattSBDD (L3) at epoch 860 (29,274 updates). Epochs are indexed from zero. Later saves at epochs 748 and 898 retained the same respective best paths and scores, confirming that both runs continued after selection.

All 131 parameter-specific optimiser counters agreed with the global update count in each selected checkpoint. Both runs averaged 34 updates per epoch. DiffSBDD completed a further 6,324 updates over 186 epochs (33.04\% beyond selection) and ScattSBDD a further 1,292 over 38 epochs (4.41\%). Neither run improved its recorded validation minimum over these intervals.

The ten-pocket pilot of 12 September and the full benchmark of 14 September used the same two checkpoint paths. The exclusion analysis used the separate 100-pocket L3 pilot list. The L4 pilot used epoch~959. The recorded counts describe the evaluated states. The maximum training budgets were unverified.

\subsubsection{PDBbind partition and sampling protocol}\label{sec:pdb-samples}
We used the 5,316 protein--ligand complexes in the PDBbind v2020 refined set~\cite{wang2004pdbbind,valsson2025pdbbind}. Preprocessing randomly partitioned complexes using seed~42 into 4,252 training, 532 validation and 532 test examples. The three partitions were stored separately. Only the training partition contributed to the empirical distribution of ligand sizes.

Both checkpoints point to the same processed directory and store identical size histograms totalling 4,252 complexes. The archived records do not establish identical training and validation membership across runs. The split holds out complexes, with no sequence or binding-site similarity threshold.

We used the same test file (\texttt{test.npz}) for both models. Each model generated 100 ligands per pocket in batches of 20, using the native ligand's atom count and the same index-based seed rule. We retained the largest fragment and applied no geometry relaxation.

Both models completed the same 530 of 532 pockets. Entries \texttt{1yc4} and \texttt{2c3l} were absent from both evaluations. The principal analysis therefore covers 53,000 samples per model. We kept measurements from the two 100-pocket pilots separate from the main evaluation.

\subsubsection{Paired evaluation of generated ligands}\label{sec:paired}
A generated molecule counts as valid if RDKit can read and sanitise it and it contains a conformer. Failed reconstructions remain in the denominator of 100 per pocket. We summarise GNINA pose and affinity scores~\cite{mcnutt2021gnina} over successfully scored molecules. Scoring coverage can differ from RDKit validity.

After removing explicit hydrogens, we collect covalent bond lengths and the angles between unordered pairs of neighbours of each central atom. For each generated ligand we compute the Wasserstein-1 distance \(W_1\) to the native ligand's empirical distribution separately for lengths (\AA{}) and angles (degrees). We average finite distances within each pocket.

These endpoints reflect bond-type frequencies and geometry within each bond type. They require no atom correspondence. We also measure the squared distance between the normalised GST descriptors of the generated and native ligands.

For each distance metric, let \(B_i\) and \(G_i\) denote the pocket means for DiffSBDD and ScattSBDD, respectively. We give the \(n\) matched pockets equal weight and report the mean paired decrease \(\Delta\) and the percentage reduction \(R\) as
\begin{equation}
 \Delta = \frac{1}{n}\sum_{i=1}^{n}(B_i-G_i),\qquad
 R = 100\left(1-\frac{\overline{G}}{\overline{B}}\right).
 \label{eq:paired-estimates}
\end{equation}
A pocket favours ScattSBDD when \(G_i<B_i\). Table~\ref{tab:pdbgeom} uses the unrounded means in Eq.~\eqref{eq:paired-estimates}. To describe variation in effect size, we also report quantiles of \(100(1-G_i/B_i)\) across pockets. Validity gains are differences in percentage points.

\subsubsection{Record matching and statistical uncertainty}\label{sec:pairedchecks}
Each PDB identifier contributed one record per model with both geometric endpoints observed. For all 1,060 records, five metrics agreed with the evaluation log at its printed precision. The pocket means reproduced all 56 finite summary statistics within \(10^{-12}\). Supplementary Table~S1 gives the paired values and source lines.

For a post hoc sensitivity analysis, we reconstructed the 100-pocket L3 pilot list from the preparation log and a separate check of the pilot input file. The two ordered lists agreed. We removed all 100 identifiers from the main evaluation and repeated the geometric comparison on the remaining 430 pockets.

For each analysis, we drew 100,000 bootstrap samples of \(n\) pockets with replacement (PCG64, seed 530138). Each draw retained both models' measurements. We recomputed the estimates in each draw and used the 2.5th and 97.5th percentiles for the 95\% confidence intervals (CIs).

Two-sided Wilcoxon signed-rank tests use the normal approximation without continuity correction. We report nominal \(p\)-values. Inference treats pockets as independent and conditions on the selected checkpoints. Related binding sites could reduce the effective sample size.

\Needspace{8\baselineskip}
\subsection{Scattering-guided selection during ligand optimisation}\label{sec:methods-search}
We first describe how the ranking rule can operate with a pocket-conditioned proposal mechanism. The reported selection experiments use the SELFIES proposals in Section~\ref{sec:selfies}. They are separate from the ScattSBDD generation experiments on PDBbind in Section~\ref{sec:methods-training}.

\subsubsection{Diversifying a parent population in a protein pocket}
The pocket-conditioned optimiser takes a trained DiffSBDD checkpoint, a protein structure, and a reference ligand \(M_0\) with a conformer. The reference defines the pocket residues and supplies the initial parent for every population slot. Its scattering descriptor is computed once and held fixed as the population evolves.

We encode each parent using its conformer coordinates and one-hot element types, partially noise its state to a chosen time \(\tau\), and run the learned reverse process in the pocket, as in Eq.~\eqref{eq:diversification-kernel}~\cite{schneuing2024diffsbdd}. The optimiser defaults to 100 noising steps, a population of 100, ten selected parents, and ten diversification rounds.

After denoising, we translate the ligand and pocket coordinates together to restore the original pocket centroid. We take the largest type channel for each output atom, reconstruct a molecule from its coordinates and element labels, and apply RDKit sanitisation and largest-fragment processing. Explicit hydrogens are not added. Geometry relaxation is optional and is disabled by default.

Only molecules returned by this processing step enter the candidate pool (\hyperlink{gst-panels}{Figure~\ref*{fig:gstworkflow}C}). At this stage a candidate has a discrete identity, an inferred bond graph, and chemically annotated atoms. This is the point at which the search can use information that was unavailable to the training loss.

\subsubsection{Scoring a candidate against the original ligand}
For each processed molecule \(M\), we construct a binary covalent adjacency matrix and extract seven attributes from RDKit in the same channel order as during training. Formal charge, hybridisation, attached-hydrogen count, aromaticity and total valence now come from the reconstructed molecule. For example, two carbon atoms can contribute different signals if only one is aromatic.

We standardise the channels and compute the two blocks of Eq.~\eqref{eq:bond-descriptor} following GeoScatt-GNN~\cite{zoubir2026geoscatt}. At \(L_H=1\), the Hann branch returns the seven channel means in Eq.~\eqref{eq:hann-depth} before spectral filtering. The diffusion branch supplies the multiscale responses on the bond graph.

We check the reference descriptor at initialisation and use Eq.~\eqref{eq:selection} to compare each candidate with \(M_0\). We clip the similarity to \([0,1]\) for numerical precision and assign zero similarity to a candidate with an unusable descriptor.

\subsubsection{Combining reference similarity with synthetic accessibility}
Let \(r(M)\) be the raw Ertl--Schuffenhauer synthetic accessibility (SA) score, with lower values indicating easier predicted synthesis~\cite{ertl2009sa}. For the corrected objectives we convert the raw score once to an accessibility reward,
\begin{equation}
 a(M)=\frac{10-r(M)}{9}.
 \label{eq:method-corrected-selection}
\end{equation}
We rank candidates in descending order of \(J_\beta\) in Eq.~\eqref{eq:selection}. The default weights are \(\beta=0.60\) for accessibility and \(1-\beta=0.40\) for scattering similarity. Comparing this score with \(a\) alone under the same proposal rule isolates the effect of including reference similarity in the ranking.

The scale of the SA input is consequential. If a scoring helper already returns a normalised reward \(u\in[0,1]\), the legacy pocket optimiser applies \(\operatorname{clip}((10-u)/9,0,1)\), which equals one throughout this interval. The legacy diagnostic in the selection benchmark applies the same second transformation without the final clip, reversing the reward ordering up to rounding ties.

We therefore use the once-normalised raw SA score in Eq.~\eqref{eq:method-corrected-selection} for both sides of the primary comparison. The legacy scores are implementation controls.

\subsubsection{Population-adaptive objective scaling}
A nominal mixture weight need not reflect the actual influence of its components when their candidate-wise variances differ. We therefore also consider a standardised objective. For the accepted population $\mathcal A_g$ at generation $g$, let $\mu_g(f)$ and $s_g(f)$ denote the mean and population standard deviation of a reward $f$. Define
\begin{equation}
 Z_g(f;M)=\frac{f(M)-\mu_g(f)}{s_g(f)}
\end{equation}
when $s_g(f)>10^{-12}$, and use a denominator of one otherwise. The standardised ranking score is
\begin{equation}
 J_{\beta,g}^{\rm std}(M)=\beta Z_g(a;M)+(1-\beta)Z_g(s_{\rm GST};M).
\end{equation}
Standardisation is performed independently in each generation before ranking. It is not a learned calibration, and the resulting scores are not directly comparable between generations.

Both weighting rules give the user a way to trade off reference retention against predicted synthetic accessibility. The original ligand remains the reference throughout the search.

\subsubsection{Selecting parents and propagating the selection}
After each pocket-conditioned round, we rank the accepted offspring and repeat up to \(k\) top-ranked parents cyclically to refill the population (\hyperlink{gst-panels}{Figure~\ref*{fig:gstworkflow}D}). Multiple copies of a molecule may occupy parent slots. If fewer than \(k\) molecules are available, we use all of them. An empty generation terminates the search.

With matched initial parents and random draws, the first proposal pool is shared across objectives. Ranking changes the selected parents and can affect offspring from the next round onwards. We retain the original ligand as the reference, record each generation and return the final population.

\subsubsection{Benchmark for the contribution of the ranking rule}\label{sec:selfies}
To examine selection under a common proposal mechanism, we evaluated the scoring rules in a separate molecular-graph benchmark. Here each offspring is proposed by attempting a single SELFIES token substitution, insertion, or deletion on a parent~\cite{krenn2020selfies} (\hyperlink{gst-panels}{Figure~\ref*{fig:gstworkflow}C}).

We decode the edited string, parse and sanitise it with RDKit, and accept it if its heavy-atom count lies between the rounded bounds \(0.85n_0\) and \(1.15n_0\), where \(n_0\) is the starting ligand's heavy-atom count. Each population slot permits up to 20 attempts.

We use canonical, non-isomeric SMILES to identify duplicates. The benchmark takes the highest-scoring distinct parent molecules, breaking ties by first occurrence, then repeats them to fill 100 slots. Duplicate offspring can still contribute to the measured population.

The benchmark crosses seven reference ligands with four random seeds and ten objective settings. The lower-SA starting group comprises entries for imatinib, gefitinib, celecoxib, and sildenafil. The higher-SA group comprises quinine, strychnine, and lovastatin.

Each reference--seed pair uses the same initial population and random seed across objectives, ten generations, and up to ten distinct parents per round. Alongside corrected SA alone, GST alone, and QED alone (quantitative estimate of drug-likeness)~\cite{bickerton2012qed}, we evaluate corrected mixtures at \(\beta=0.60\) and \(0.90\).

Three further mixtures use \(\beta=0.25,0.50,0.75\) after centring each component by its current generation mean and scaling by its population standard deviation. This makes the trade-off sensitive to the spread of scores among contemporaneous candidates. A constant component contributes zero after centring. The legacy SA condition and its mixture at \(\beta=0.60\) complete the ten settings.

We evaluate the entire accepted offspring population in each generation, before parent selection. Reference similarity is measured independently of the GST descriptor by the Tanimoto coefficient between 2,048-bit Morgan fingerprints of radius two~\cite{rogers2010ecfp}. We also record raw SA, QED, the fraction of distinct canonical structures, and mean heavy-atom count.

A joint criterion counts a candidate when its Tanimoto similarity is at least \(0.40\) and its raw SA satisfies \(r(M)\leq\max\{3.5,r(M_0)\}\). The denominator is the number of accepted offspring in that generation. Comparisons use matched reference--seed runs and distinguish the two starting groups.

\Needspace{5\baselineskip}
\subsubsection{Paired analysis of optimisation trajectories}
For each reference--seed combination we compare the mean of the complete final offspring population before parent selection. We report paired differences, favourable run counts and exploratory Wilcoxon signed-rank tests across matched combinations.

The four seeds per ligand describe variation within a reference. We therefore report results by ligand and repeat the comparison of joint success between the standardised equal-weight mixture and SA alone after omitting each lower-SA reference in turn.

We added the higher-SA group after the initial analysis and report both groups separately. Unless a multiplicity correction is specified, \(p\)-values are nominal.

\clearpage
\setlength{\intextsep}{10pt plus 1pt minus 1pt}
\setlength{\textfloatsep}{12pt plus 1pt minus 1pt}
\setlength{\floatsep}{12pt plus 1pt minus 1pt}
\section{Results and discussion}\label{sec:results}
\subsection{Ligand geometry before relaxation}\label{sec:geometry}
\subsubsection{Bond distributions across 530 matched PDBbind pockets}
ScattSBDD (L3) reduced the mean bond-length \(W_1\) from \(0.155742\) to \(0.081435\)~\AA{} relative to DiffSBDD (Table~\ref{tab:pdbgeom}). The reduction was 47.71\% (95\% CI 47.02--48.40\%). All 530 pockets favoured ScattSBDD.

The mean paired decrease was \(0.07431\)~\AA{} (95\% CI \(0.07264\)--\(0.07600\)~\AA{}). The smallest decrease was \(0.02309\)~\AA{} in \texttt{6d3q}, the median was \(0.07207\)~\AA{} and the largest was \(0.15695\)~\AA{} in \texttt{3f3e}.

\begin{table}[!htbp]
\caption{\textbf{Paired comparison of DiffSBDD and ScattSBDD.} Effects are reductions in mean distance or gains in validity in percentage points (pp). Intervals use 100,000 paired bootstrap samples. The last column counts pockets favouring ScattSBDD.}
\label{tab:pdbgeom}
\centering\small\setlength{\tabcolsep}{3.0pt}\renewcommand{\arraystretch}{1.08}
\begin{tabular*}{\linewidth}{@{\extracolsep{\fill}}lrrrrr@{}}
\toprule
\thd{Endpoint} & \thd{DiffSBDD} & \thd{ScattSBDD (L3)} & \thd{Effect} & \thd{95\% CI} & \thd{Improved} \\
\midrule
\multicolumn{6}{@{}l}{\textbf{Full benchmark \(\boldsymbol{(n=530)}\)}}\\[2pt]
Bond-length \(W_1\) (\AA{}) & 0.155742 & \textbf{0.081435} & 47.71\% & 47.02--48.40\% & 530/530 \\
Bond-angle \(W_1\) (\(^{\circ}\)) & 16.4078 & \textbf{13.8981} & 15.30\% & 14.55--16.05\% & 509/530 \\
GST distance & 0.9267 & \textbf{0.8219} & 11.31\% & 9.68--12.90\% & 395/530 \\
RDKit validity & 88.07\% & \textbf{90.34\%} & +2.27 pp & 1.81--2.74 pp & 325/530 \\
\midrule
\multicolumn{6}{@{}l}{\textbf{After excluding the L3 pilot list \(\boldsymbol{(n=430)}\)}}\\[2pt]
Bond-length \(W_1\) (\AA{}) & 0.155662 & \textbf{0.081330} & 47.75\% & 46.99--48.51\% & 430/430 \\
Bond-angle \(W_1\) (\(^{\circ}\)) & 16.3875 & \textbf{13.9192} & 15.06\% & 14.22--15.91\% & 411/430 \\
\bottomrule
\end{tabular*}
\end{table}

Bond-angle \(W_1\) fell in 509 pockets and rose in 21. The mean decrease was \(2.5097^\circ\) (95\% CI \(2.3830^\circ\)--\(2.6387^\circ\)), equivalent to a relative reduction of 15.30\% (95\% CI 14.55--16.05\%).

Neither geometric endpoint had ties. The signed-rank statistics were \(W=0\) for lengths and \(W=849\) for angles (both nominal \(p<0.001\)). Supplementary Table~S2 gives absolute and relative effect sizes.

Of 53,000 samples per model, 46,676 DiffSBDD ligands and 47,879 ScattSBDD ligands passed RDKit validation. The difference of 1,203 molecules corresponds to a gain of 2.27 percentage points (95\% CI 1.81--2.74). Validity rose in 325 pockets, remained unchanged in 52 and fell in 153.

\subsubsection{Geometry outside the pilot set}\label{sec:roster}
All 100 L3 pilot identifiers were present in the full benchmark. Removing them changed the reduction in mean bond-length \(W_1\) by 0.04 percentage points, from 47.71\% to 47.75\% (95\% CI 46.99--48.51\%). Each of the 430 remaining pockets favoured ScattSBDD.

The reduction in mean bond-angle \(W_1\) was 15.06\% (95\% CI 14.22--15.91\%), with decreases in 411 of 430 pockets. This post hoc comparison uses the same generation run throughout (Supplementary Table~S4). Removing any 100 pockets left reductions of at least 45.16\% for lengths and 12.20\% for angles (\ref{app:bounds}).

\subsubsection{Variation across pockets and agreement with the GST descriptor}\label{sec:pairedresults}
\begin{figure}[!ht]
\centering
\includegraphics[width=.94\linewidth]{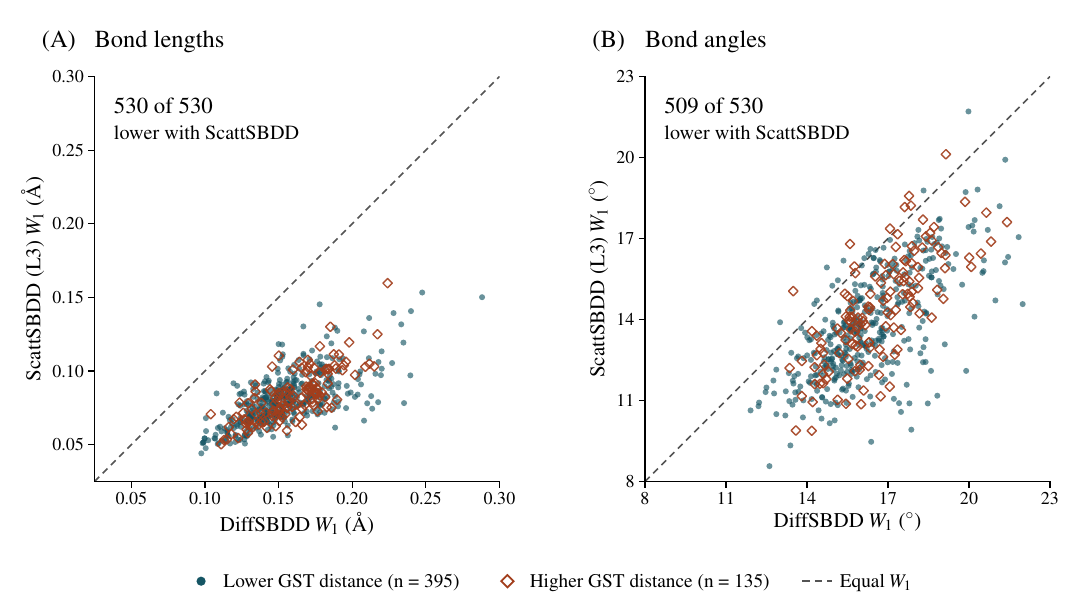}\par
\vspace{2pt}
\includegraphics[width=.94\linewidth]{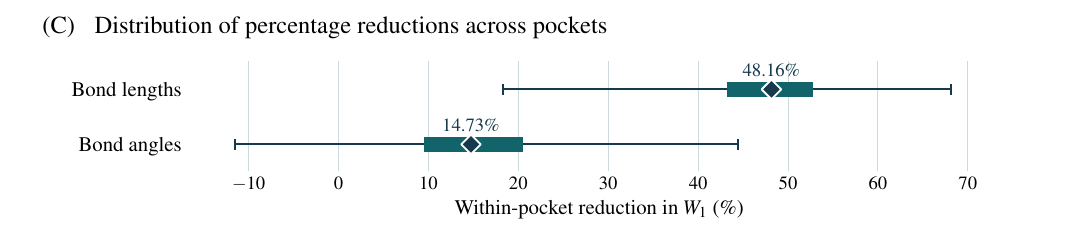}
\caption{Paired geometry in 530 pockets. Each point shows a pocket for (A) lengths or (B) angles. Points below the diagonal favour ScattSBDD. Marker shape indicates whether GST distance fell or rose. (C) Within-pocket percentage reductions. Diamonds mark medians, thick bars span the middle 50\% and whiskers show the full range. Positive values favour ScattSBDD.}\label{fig:gstgeom}
\end{figure}

The median within-pocket reduction in bond-length \(W_1\) was 48.16\% (interquartile range 43.20--52.79\%). For bond angles, the median was 14.73\% (9.52--20.51\%). Figure~\ref{fig:gstgeom} shows the individual pairs and the distribution of their relative changes.

ScattSBDD moved closer to the native GST descriptor in 395 pockets and further away in 135. In a post hoc analysis of the latter group, bond-length \(W_1\) decreased in all 135 pockets and bond-angle \(W_1\) decreased in 127.

\clearpage

\subsubsection{Scattering depth in the two 100-pocket pilots}\label{sec:depth}
The L3 and L4 pilots reduced mean bond-length \(W_1\) by 47.59\% and 34.64\%, respectively (Table~\ref{tab:pilots}). The corresponding reductions in bond-angle \(W_1\) were 16.30\% and 7.62\%.
\begin{table}[!ht]
\caption{\textbf{Separate pilot evaluations.} Mean \(W_1\) and relative reductions are computed within each pilot. \(L\) counts scattering layers including the input.}
\label{tab:pilots}
\centering\small\setlength{\tabcolsep}{3pt}
\begin{tabular*}{\linewidth}{@{\extracolsep{\fill}}lrrrrrr@{}}
\toprule
 & \multicolumn{3}{c}{\thd{Bond lengths (\AA{})}} & \multicolumn{3}{c}{\thd{Bond angles (\(^{\circ}\))}}\\
\cmidrule(lr){2-4}\cmidrule(l){5-7}
\thd{Pilot} & \thd{DiffSBDD} & \thd{ScattSBDD} & \thd{Reduction} & \thd{DiffSBDD} & \thd{ScattSBDD} & \thd{Reduction}\\
\midrule
L3 & 0.156098 & 0.081818 & 47.59\% & 16.4961 & 13.8073 & 16.30\%\\
L4 & 0.156098 & 0.102022 & 34.64\% & 16.4961 & 15.2399 & 7.62\%\\
\bottomrule
\end{tabular*}
\end{table}

The L3 pilot and the main evaluation used separate generation runs. The two pilots used different ScattSBDD checkpoints, and the full L4 pocket list was unavailable. Table~\ref{tab:pilots} therefore compares the observed configurations descriptively.

\clearpage
\subsection{Predicted interactions and molecular property distributions}
The GNINA scores and property distributions come from separate benchmark summaries. We report the original aggregate estimates and tests. The paired records used for Table~\ref{tab:pdbgeom} contain neither GNINA scores nor finite Vina values.

\begin{table}[!ht]
\caption{\textbf{GNINA predictions on PDBbind.} Each score is the mean of the indicated pocket-level statistic. Higher predicted scores are preferred. The last row gives scoring coverage.}
\label{tab:pdbgnina}
\centering\small
\begin{tabular*}{\linewidth}{@{\extracolsep{\fill}}lrrr@{}}
\toprule
\thd{Metric} & \thd{DiffSBDD} & \thd{ScattSBDD (L3)} & \thd{Change} \\
\midrule
CNNaffinity mean & 4.641547 & \textbf{4.756647} & \textbf{+2.48\%} \\
CNNaffinity median & 4.641898 & \textbf{4.774899} & \textbf{+2.87\%} \\
CNNaffinity best & 6.665827 & \textbf{6.704413} & \textbf{+0.58\%} \\
\addlinespace[3pt]
CNNscore mean & 0.340557 & \textbf{0.368198} & \textbf{+8.12\%} \\
CNNscore median & 0.309068 & \textbf{0.346521} & \textbf{+12.12\%} \\
CNNscore best & 0.822152 & \textbf{0.833786} & \textbf{+1.42\%} \\
\addlinespace[3pt]
Scored molecules & 46,897 & \textbf{48,002} & \textbf{+1,105} \\
\bottomrule
\end{tabular*}
\end{table}
All six GNINA summaries favoured ScattSBDD (Table~\ref{tab:pdbgnina}). The original analysis reported higher mean CNNaffinity in 361 of 530 pockets (paired Wilcoxon \(p=1.59\times10^{-17}\)) and a higher mean of pocket-level median CNNscores (paired Wilcoxon \(p=4.00\times10^{-24}\)).

GNINA scored 88.48\% of DiffSBDD samples and 90.57\% of ScattSBDD samples. Differences in scoring coverage can affect the means. Both GNINA endpoints are computational predictions.

GNINA returned scores for 221 more samples than passed RDKit validation for DiffSBDD and 123 more for ScattSBDD. All 1,060 pocket means were finite for each geometric endpoint. The records do not identify how many molecules contributed to each mean or which also received GNINA scores.

\begin{table}[!ht]
\caption{\textbf{Agreement with reference property distributions.} Bold values indicate the smaller \(W_1\) for each property. Negative reductions indicate greater distance from the reference.}
\label{tab:pdbdist}
\centering\small
\begin{tabular*}{\linewidth}{@{\extracolsep{\fill}}lrrr@{}}
\toprule
\thd{Property} & \thd{DiffSBDD} & \thd{ScattSBDD (L3)} & \thd{Reduction} \\
\midrule
QED & \textbf{0.0683} & 0.0756 & \thd{\(-\)10.69\%} \\
SA & 1.0689 & \textbf{1.0560} & \textbf{+1.21\%} \\
LogP & \textbf{0.9695} & 0.9870 & \thd{\(-\)1.81\%} \\
Lipinski & 0.5529 & \textbf{0.5275} & \textbf{+4.59\%} \\
Vina & 10.6847 & \textbf{10.5530} & \textbf{+1.23\%} \\
CNNaffinity & 2.0071 & \textbf{1.8888} & \textbf{+5.89\%} \\
\bottomrule
\end{tabular*}
\end{table}
Four of six distributions moved closer to the reference (Table~\ref{tab:pdbdist}). The largest reductions in \(W_1\) occurred for CNNaffinity (5.89\%) and Lipinski (4.59\%). QED and LogP moved further from their reference distributions.

\smallskip\noindent\textbf{Diversity and validity.} We divided the number of distinct valid molecules by the valid count in each pocket. Mean uniqueness was 99.72\% for both models. Mean recorded Tanimoto diversity fell from 0.8334 to 0.8117, with lower values for ScattSBDD in 385 pockets.

Both geometric distances decreased in all 145 pockets where diversity increased. The reductions in mean \(W_1\) were 47.01\% for lengths and 18.25\% for angles. In the 52 pockets with equal valid counts, the corresponding reductions were 47.94\% and 17.76\% (post hoc analyses, Supplementary Table~S7).

\clearpage
\subsection{Reference retention in the SELFIES selection benchmark}
The SELFIES benchmark compared ten objectives for seven starting ligands and four seeds under a common proposal rule (Section~\ref{sec:selfies}). Each of the 280 runs used 100 population slots for ten generations. The tables report eight objectives. Figures~\ref{fig:opta} and~\ref{fig:optb} also show two legacy controls.

\begin{table}[!ht]
\caption{\textbf{Four lower-SA references.} Means \(\pm\) descriptive standard deviations across 16 final populations per objective. Joint denotes the fraction with Tanimoto \(\geq 0.40\) and raw SA \(\leq 3.5\). Bold indicates the best means at the displayed precision.}
\label{tab:opta}
\centering\small\setlength{\tabcolsep}{3.5pt}
\begin{tabular*}{\linewidth}{@{\extracolsep{\fill}}lrrrr@{}}
\toprule
\thd{Objective} & \thd{Tanimoto \(\uparrow\)} & \thd{SA \(\downarrow\)} & \thd{QED \(\uparrow\)} & \thd{Joint \(\uparrow\)} \\
\midrule
QED & 0.159\,\(\pm\)\,0.027 & 5.16\,\(\pm\)\,0.51 & \thd{0.743\,\(\pm\)\,0.058} & 0.000 \\
Corrected SA & 0.272\,\(\pm\)\,0.041 & \thd{3.66\,\(\pm\)\,0.19} & 0.513\,\(\pm\)\,0.101 & 0.152 \\
GST only & 0.260\,\(\pm\)\,0.046 & 4.37\,\(\pm\)\,0.22 & 0.459\,\(\pm\)\,0.108 & 0.100 \\
\addlinespace[3pt]
Raw, \(\beta=0.60\) & 0.313\,\(\pm\)\,0.041 & 3.75\,\(\pm\)\,0.25 & 0.488\,\(\pm\)\,0.123 & 0.233 \\
Raw, \(\beta=0.90\) & 0.298\,\(\pm\)\,0.044 & \thd{3.66\,\(\pm\)\,0.12} & 0.512\,\(\pm\)\,0.104 & 0.206 \\
\addlinespace[3pt]
Standardised, \(\beta=0.25\) & 0.322\,\(\pm\)\,0.033 & 3.80\,\(\pm\)\,0.19 & 0.486\,\(\pm\)\,0.127 & 0.242 \\
Standardised, \(\beta=0.50\) & \thd{0.336\,\(\pm\)\,0.028} & 3.77\,\(\pm\)\,0.21 & 0.471\,\(\pm\)\,0.112 & \textbf{0.253} \\
Standardised, \(\beta=0.75\) & 0.315\,\(\pm\)\,0.046 & 3.74\,\(\pm\)\,0.19 & 0.472\,\(\pm\)\,0.102 & 0.221 \\
\bottomrule
\end{tabular*}
\end{table}
For the four lower-SA references (mean initial SA 2.39), the standardised equal-weight mixture raised final Tanimoto similarity from 0.272 to 0.336 relative to SA alone (Table~\ref{tab:opta}). Similarity increased in 15 of 16 matched runs (nominal \(p<0.001\)).

Joint success rose from 15.19\% to 25.31\%, a gain of 10.13 percentage points using unrounded means (nominal \(p=0.010\)). Mean raw SA rose by 0.110 (\(p=0.130\)).

Of 1,600 final population slots per rule, 243 met both criteria with SA alone and 405 with the equal-weight mixture. The paired analysis used 16 reference--seed pairs, four for each starting ligand.

\subsubsection{Consistency of the selection gain across references}
All five mixtures used the same accessibility reward as the SA-only control. The standardised equal-weight mixture gave the largest mean gain in reference retention. The raw mixture with \(\beta=0.90\) increased similarity by 0.026 with a mean raw SA change of only 0.003 (Table~\ref{tab:optgain}).

Four of five Tanimoto comparisons met the Bonferroni threshold of \(0.05/5\) in this exploratory analysis. Table~\ref{tab:optref} gives separate results for each starting ligand.

\begin{table}[!ht]
\caption{\textbf{Gains over corrected SA alone for the four lower-SA references.} Relative gains use unrounded means. SA cost is the paired increase in raw SA. Wins and nominal Wilcoxon \(p\)-values refer to Tanimoto similarity.}
\label{tab:optgain}
\centering\small\setlength{\tabcolsep}{4pt}
\begin{tabular*}{\linewidth}{@{\extracolsep{\fill}}lrrrrr@{}}
\toprule
\thd{GST mixture} & \thd{Tanimoto gain} & \thd{Joint gain} & \thd{SA cost} & \thd{\(p\)-value} & \thd{Wins} \\
\midrule
Raw, \(\beta=0.60\) & +14.8\% & +53.5\% & +0.095 & 0.002 & 14/16 \\
Raw, \(\beta=0.90\) & +9.4\% & +35.8\% & \textbf{+0.003} & 0.021 & 12/16 \\
\addlinespace[3pt]
Standardised, \(\beta=0.25\) & +18.1\% & +59.7\% & +0.138 & 0.003 & 13/16 \\
Standardised, \(\beta=0.50\) & \textbf{+23.5\%} & \textbf{+66.7\%} & +0.110 & \(<\)0.001 & \textbf{15/16} \\
Standardised, \(\beta=0.75\) & +15.8\% & +45.3\% & +0.075 & 0.002 & 13/16 \\
\bottomrule
\end{tabular*}
\end{table}
The relative gain in joint success was 66.7\% for the equal-weight mixture. All four references contributed positive mean changes. Omitting each reference in turn gave gains ranging from 7.58 to 12.92 percentage points.

\clearpage
\subsubsection{Structural drift over successive generations}
At generation three, mean Tanimoto similarity was 0.377 with corrected SA alone and 0.383 with the standardised equal-weight mixture. By generation ten these values were 0.272 and 0.336. Thus the gap grew from 0.006 to 0.064 as both populations moved away from the reference.

\begin{figure}[!ht]
\centering\includegraphics[width=\linewidth]{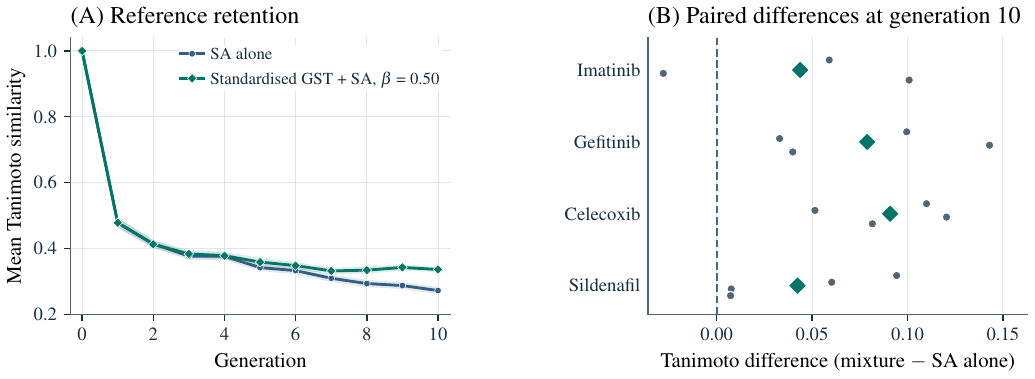}
\caption{Reference retention under two SELFIES ranking rules. (A) Mean Tanimoto similarity across the 16 lower-SA runs. Shaded bands show descriptive standard errors across runs. (B) Final differences between the equal-weight mixture and SA alone for each seed (circles) and their means by reference (diamonds). Positive differences favour the mixture.}\label{fig:gstretention}
\end{figure}

The widening gap in Figure~\ref{fig:gstretention} reflects slower loss of the local graph features measured by Morgan fingerprints.

\begin{table}[!ht]
\caption{\textbf{Reference retention by starting ligand.} Spearman's \(\rho\) compares GST and Morgan similarities in generation one (400 candidates per reference). Gains compare the equal-weight rule with SA alone in generation ten, averaged across four matched seeds.}
\label{tab:optref}
\centering\small
\begin{tabular*}{\linewidth}{@{\extracolsep{\fill}}lrrr@{}}
\toprule
\thd{Reference} & \thd{Spearman's \(\rho\)} & \thd{Tanimoto gain} & \thd{Joint success gain (pp)} \\
\midrule
Imatinib & 0.69 & +0.044 & +6.00 \\
Gefitinib & 0.90 & +0.079 & +17.75 \\
Celecoxib & 0.87 & +0.091 & +15.00 \\
Sildenafil & 0.89 & +0.042 & +1.75 \\
\midrule
\textbf{Pooled} & \textbf{0.78} & \textbf{+0.064} & \textbf{+10.13} \\
\bottomrule
\end{tabular*}
\end{table}
All four references favoured the mixture (Figure~\ref{fig:gstretention} and Table~\ref{tab:optref}). The first-generation rank correlation between GST and Morgan similarity was 0.78. Morgan similarity serves only as an evaluation measure.

GST alone produced a final SA of 4.37 and Tanimoto similarity of 0.260, compared with 3.66 and 0.272 for SA alone. The equal-weight mixture retained more similarity than either reward alone.

\subsubsection{Trade-offs between retention, accessibility and drug-likeness}
For the standardised equal-weight mixture, mean QED fell by 0.042 relative to SA alone (\(p=0.175\)). Compared with QED-only selection, the same mixture raised Tanimoto similarity by 0.177 and lowered raw SA by 1.39 at a QED cost of 0.272.

\clearpage
\subsubsection{Selection from higher-SA starting ligands}
The three higher-SA references had a mean initial SA of 4.98. We added these references after the first analysis to examine how the ranking rules behaved when the starting structures were more difficult to synthesise according to the SA score.

\begin{table}[!ht]
\caption{\textbf{Three higher-SA references.} Final-generation means across 12 runs per objective. Joint is the fraction with Tanimoto \(\geq 0.40\) and raw SA \(\leq \max\{3.5,r(M_0)\}\), where \(r(M_0)\) is the starting ligand's SA score. Bold marks the best mean in each column.}
\label{tab:optb}
\centering\small
\begin{tabular*}{\linewidth}{@{\extracolsep{\fill}}lrrrr@{}}
\toprule
\thd{Objective} & \thd{Tanimoto \(\uparrow\)} & \thd{SA \(\downarrow\)} & \thd{QED \(\uparrow\)} & \thd{Joint \(\uparrow\)} \\
\midrule
QED & 0.144 & 5.18 & \textbf{0.786} & 0.012 \\
Corrected SA & 0.120 & \textbf{2.56} & 0.399 & 0.000 \\
GST only & \textbf{0.242} & 5.70 & 0.621 & \textbf{0.026} \\
\addlinespace[3pt]
Raw, \(\beta=0.60\) & 0.120 & 2.60 & 0.401 & 0.001 \\
Raw, \(\beta=0.90\) & 0.124 & 2.57 & 0.398 & 0.001 \\
\addlinespace[3pt]
Standardised, \(\beta=0.25\) & 0.131 & 2.90 & 0.364 & 0.006 \\
Standardised, \(\beta=0.50\) & 0.124 & 2.63 & 0.373 & 0.001 \\
Standardised, \(\beta=0.75\) & 0.124 & 2.59 & 0.405 & 0.001 \\
\bottomrule
\end{tabular*}
\end{table}
For these references, SA alone gave a final mean SA of 2.56 (Table~\ref{tab:optb}). Combining GST and SA at equal standardised weights changed Tanimoto similarity from 0.120 to 0.124 and raw SA from 2.56 to 2.63. Joint success was close to zero with both rules.

Ranking by GST alone retained more similarity (0.242) at a substantial cost in accessibility (raw SA 5.70). The first-generation rank correlation between GST and Morgan similarity was 0.45 in this group, compared with 0.78 in the lower-SA group.

\subsubsection{Association between the component rewards and the final ranking}
For the raw mixture at \(\beta=0.60\), mean rank correlations of the combined score with GST and SA rewards were 0.88 and 0.96 for the lower-SA group. The corresponding values for the higher-SA group were 0.37 and 0.95.

With equal standardised weights, the two correlations were 0.93 and 0.94 for the lower-SA group and 0.42 and 0.91 for the higher-SA group. Thus the combined score varied more closely with GST similarity in the lower-SA group under both ranking rules.

\subsubsection{Effect of reward normalisation}

\begin{figure}[!ht]
\centering\includegraphics[width=0.965\linewidth]{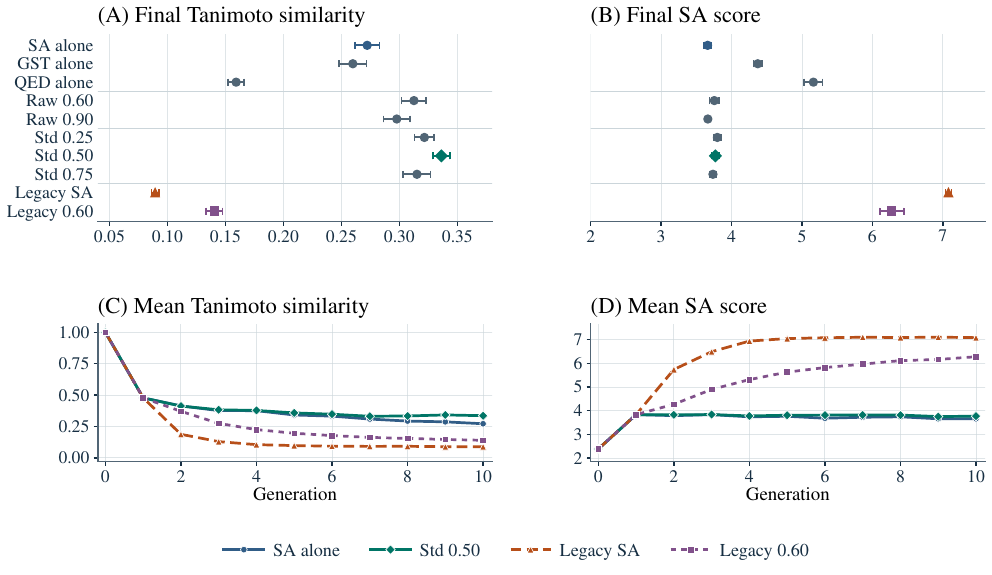}
\caption{Lower-SA references (16 runs per objective). (A, B) Final means with one descriptive standard error across runs. (C, D) Mean trajectories for the corrected SA and equal-weight rules and the two legacy controls. Numbers give the SA weight \(\beta\). Std denotes standardised rewards.}\label{fig:opta}
\end{figure}

\begin{figure}[!ht]
\centering\includegraphics[width=0.965\linewidth]{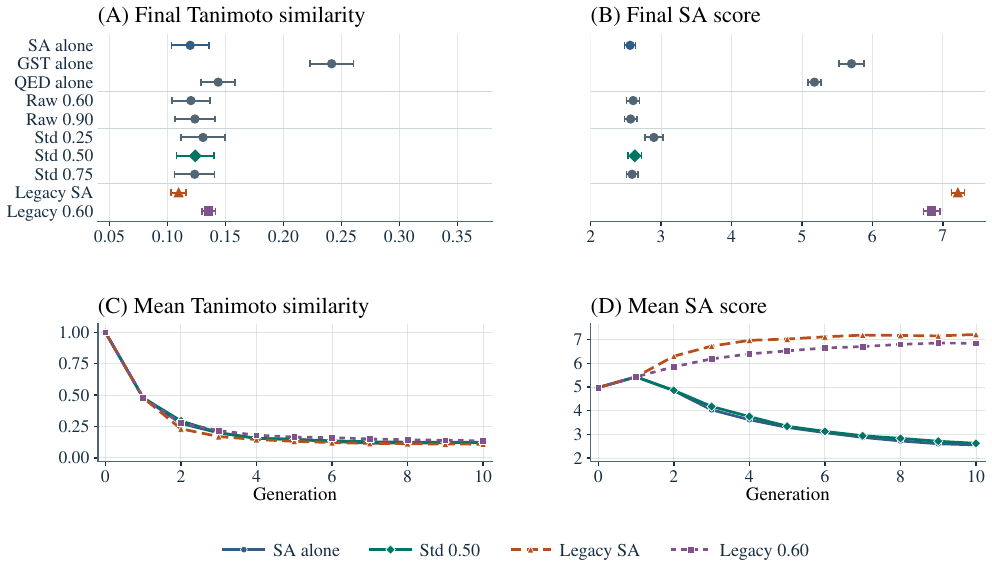}
\caption{Higher-SA references (12 runs per objective). (A, B) Final means with one descriptive standard error across runs. (C, D) The corrected SA and standardised equal-weight trajectories largely overlap. Labels follow Figure~\ref{fig:opta}.}\label{fig:optb}
\end{figure}

Figures~\ref{fig:opta} and~\ref{fig:optb} show the final populations and their trajectories. The second transformation in the legacy SA control reversed the reward ordering. The legacy SA-only rule produced final SA scores of 7.08 and 7.21 in the lower- and higher-SA groups, respectively. All reported gains use the corrected SA-only rule as the comparator.
\clearpage

\clearpage
\subsection{How scattering connects atom types and ligand geometry}\label{sec:discussion}

\subsubsection{Structural supervision before bond assignment}
An atom can change its chemical neighbourhood even when the total distance error stays constant. In Proposition~\ref{prop:typed}, exchanging two atoms of the same type leaves the scattering descriptor unchanged. A second exchange moves different types into those neighbourhoods. The second raw moment of the first-order response to \(I-P\) differs despite equal distance losses.

ScattSBDD extends the representation used in GeoScatt-GNN~\cite{zoubir2026geoscatt} to differentiable supervision. Moving an atom changes the graph weights, while changing its predicted type alters the signal on that graph. Both changes propagate through the scattering loss to the same denoiser.

The filter \(P-P^2\) gives identical pooled responses in the same example. The distinction therefore depends on the scale. The proof establishes this property for a specific construction. The benchmark evaluates the four scales together.

\subsubsection{Bond distributions after reconstruction}
Across the 530 pockets, the median reduction in bond-length \(W_1\) was close to the reduction in the overall mean. Even the smallest within-pocket reduction was 18.31\%. Excluding the pilot list left the overall effect almost unchanged.

This agreement did not require every pocket to move closer to its native scattering descriptor. For example, 127 of the 135 pockets with a higher GST distance improved on both geometric endpoints. The scattering descriptor pools atomic features over a distance graph, whereas the two \(W_1\) metrics summarise reconstructed covalent neighbourhoods.

Both models used the same sampling budget and validation criterion. ScattSBDD reached its selected checkpoint after 10,132 more updates than DiffSBDD (52.93\%). The measured difference between these checkpoints includes any contribution from training duration or initialisation.

DiffSBDD retained its best validation score for 186 further epochs. Validation loss alone cannot establish how bond-length \(W_1\) changed during that interval. Our confidence intervals quantify variation across pockets. Isolating the contribution of GST would require matched update counts across independent training seeds.

\subsubsection{The role of the reference ligand}
During denoising, the native ligand supplies a geometric target. During SELFIES optimisation, the starting ligand supplies a fixed point of comparison across generations. The second use of scattering was most effective for the four lower-SA references, where mean gains in joint success ranged from 1.75 percentage points for sildenafil to 17.75 for gefitinib.

\section{Conclusion}\markboth{Discussion and conclusion}{}
ScattSBDD uses the predicted positions and types of atoms to supervise ligand geometry before bond assignment. The multiscale loss distinguishes rearrangements with equal coordinate and pairwise-distance losses and leaves the DiffSBDD sampling procedure unchanged.

For the evaluated checkpoints, mean bond-length and bond-angle Wasserstein distances fell by 47.71\% and 15.30\%, respectively. RDKit validity rose by 2.27 percentage points. In the separate SELFIES study, GST-guided selection increased reference retention for the four lower-SA starting ligands.

The bond-length result was the most consistent. Before geometry relaxation, ScattSBDD produced a closer match to the native bond-length distribution in all 530 pockets, including all 430 outside the pilot list.

\clearpage
\appendix
\setcounter{figure}{0}
\renewcommand{\theHfigure}{appendixA.\arabic{figure}}
\section{Sensitivity to the choice of excluded pockets}\label{app:bounds}
\markboth{Sensitivity to pocket exclusion}{}
The pilot analysis excludes one set of 100 identifiers. To determine how much the choice of identifiers could affect the result, we calculated the smallest and largest reductions in mean \(W_1\) obtainable by removing any given number of pockets.

\begin{figure}[!ht]
\centering
\includegraphics[width=.97\linewidth]{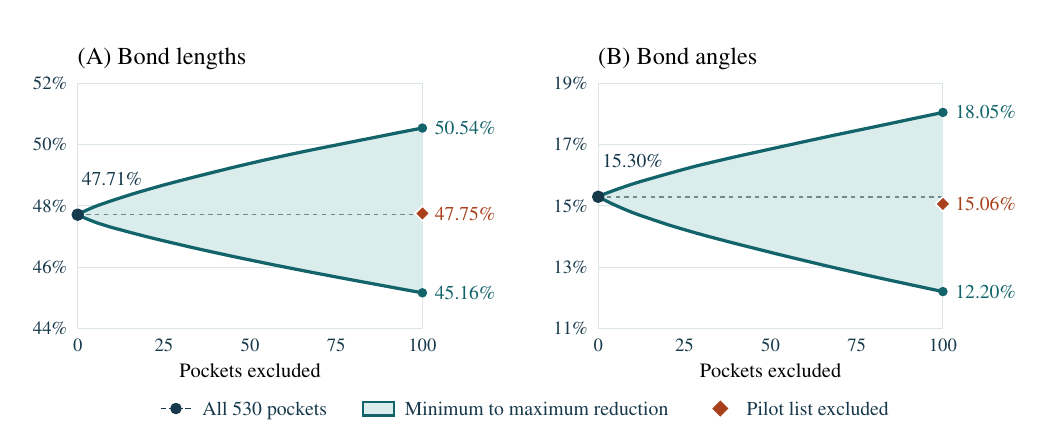}
\caption{Range of reductions in mean \(W_1\) under pocket exclusion. The shaded region spans the smallest and largest reductions attainable for each number of exclusions. Diamonds mark the result after removing the L3 pilot identifiers. The bounds are deterministic for the observed sample.}
\label{fig:exclusion}
\end{figure}

For each endpoint we examined all subset sizes from 530 down to 430. With 430 pockets retained, the smallest reduction was 45.16\% for bond lengths and 12.20\% for angles (Figure~\ref{fig:exclusion}). The two sets of 100 exclusions that attained these minima shared 44 identifiers.

\noindent\textbf{Proof of the bounds.}
Let \(B_i>0\) and \(G_i\) be the paired pocket means from Eq.~\eqref{eq:paired-estimates}. For any retained set \(S\) of size \(k\), write the reduction as a fraction \(r(S)\). For a proposed lower bound \(r\), define
\[
 r(S)=\frac{\sum_{i\in S}(B_i-G_i)}{\sum_{i\in S}B_i},
 \qquad z_i(r)=(B_i-G_i)-rB_i.
\]
Then \(\sum_{i\in S} z_i(r)=[r(S)-r]\sum_{i\in S}B_i\). Let \(S_-\) index the \(k\) smallest values of \(z_i(r)\). If their sum is zero, every other set of size \(k\) has a nonnegative sum. Hence \(r(S)\ge r\) for every such set, with equality for \(S_-\). Taking the \(k\) largest values proves the upper bound in the same way. \hfill\(\square\)

\noindent\textbf{Calculation.} At the full-set reduction the residuals sum to zero. The \(k\) smallest therefore have a nonpositive sum, and the \(k\) largest have a nonnegative sum. We selected the relevant \(k\) pockets and updated \(r\) to their reduction. We repeated this step until their residuals summed to zero.

Each step with nonzero sum strictly decreases the candidate minimum or increases the candidate maximum. Since only finitely many subsets exist, the procedure terminates. We verified all zero sums using exact arithmetic on the archived decimal values (Supplementary Table~S6).

These bounds describe sensitivity to the composition of this benchmark for the two selected checkpoints. They require no independence assumption across pockets and provide no estimate of variation across training runs.

\end{document}